%% file: main.tex
\documentclass[10pt]{article} 
\usepackage[preprint]{tmlr}

\input{math_commands.tex}

\usepackage{hyperref}
\hypersetup{hidelinks,bookmarksdepth=2}
\usepackage{url}
\usepackage{graphicx}
\usepackage{subcaption}
\usepackage{booktabs}
\usepackage{array}
\usepackage{placeins}
\usepackage{float}
\usepackage{amsmath}
\usepackage{textcomp}
\usepackage{enumitem}
\usepackage[table]{xcolor}
\definecolor{rowhi}{HTML}{EEF4FE}
\usepackage{tikz}

\title{Compute, Commit, Retrieve: How Recurrent Computation\\
Reaches Attention Memory in Hybrid Language Models}

\author{\name Yihao Liang \quad Niraj K. Jha \\
      \addr Princeton University}

\def\month{MM}  
\def\year{YYYY} 
\def\openreview{\url{https://openreview.net/forum?id=XXXX}} 

\newcommand{\Ekv}{E_{\mathrm{KV}}}
\newcommand{\Es}{E_{S}}

\begin{document}
\raggedbottom

\maketitle

\input{sections/abstract.tex}

\input{sections/introduction.tex}

\input{sections/related_work.tex}

\input{sections/method.tex}

\input{sections/results.tex}

\input{sections/discussion.tex}

\input{sections/conclusion.tex}

\FloatBarrier

\bibliography{references}
\bibliographystyle{tmlr}

\clearpage
\appendix
\input{sections/appendix_roadmap.tex}

\input{sections/appendix_protocol.tex}

\FloatBarrier
\input{sections/appendix_controls.tex}

\FloatBarrier
\input{sections/appendix_localization.tex}

\FloatBarrier
\input{sections/appendix_longctx_binding.tex}

\FloatBarrier
\input{sections/appendix_natural_language.tex}

\end{document}

%% file: math_commands.tex
\usepackage{amsmath,amsfonts,bm}

\def\eqref#1{equation~\ref{#1}}

\def\1{\bm{1}}

\DeclareMathAlphabet{\mathsfit}{\encodingdefault}{\sfdefault}{m}{sl}
\SetMathAlphabet{\mathsfit}{bold}{\encodingdefault}{\sfdefault}{bx}{n}



%% file: sections/abstract.tex
\begin{abstract}
Hybrid language models interleave recurrent and attention layers, writing a fixed-size recurrent state and a key-value (KV) cache in sequence. On exact retrieval across four hybrid models, swapping the final state flips none of the answers. However, replacing recurrent-block contributions during prefill flips all of them. A query-time swap measures only what the final state holds; it misses what earlier recurrence already wrote into the KV cache. These results support a \emph{compute-commit-retrieve} pathway: Recurrent blocks compute, attention layers commit to the KV cache, and the query retrieves. We trace this pathway by replacing recurrent-block contributions during prefill with counterfactual ones, recomputing $(\mathrm{KV}^{\ast}, S^{\ast})$, and keeping only one modified memory before the query. Keeping only $\mathrm{KV}^{\ast}$ preserves 70-93\% of the prefill shift in answer margin, whereas keeping only $S^{\ast}$ flips no answer. On exact retrieval, this KV-carried shift lies mainly at the evidence token, inside the value vectors of a few deep attention KV heads. Under competing facts, entity-label bindings lie at each name, or at the next token in the Mamba-2 model, and resolve at read time. The same pathway extends to 8k-token contexts and complete generated outputs across SQuAD, reasoning, dialogue, and biographies. Overwriting only the KV entries of an edited SQuAD name and its next token recovers 84-93\% of edited answers while recomputing four tokens instead of about 100. Evaluating a memory in a multi-memory model, therefore, requires tracing what it writes during prefill, not only what it holds at query time.
\end{abstract}

%% file: sections/introduction.tex
\section{Introduction}

Modern hybrid language models interleave recurrent layers with standard attention layers to limit the memory growth of long-context inference. The model builds two distinct memories in sequence as it reads a prompt: Recurrent layers update a fixed-size state, whereas attention layers append token-level keys and values to a key-value (KV) cache. Recurrent blocks run ahead of attention. Qwen3.5~\citep{qwen3.5}, for example, places three Gated DeltaNet (GDN) layers~\citep{yang2025gated} before each attention layer. Attention, therefore, writes its KV cache from representations already shaped by recurrent computation.

\begin{figure}[t]
\centering
\includegraphics[width=\textwidth]{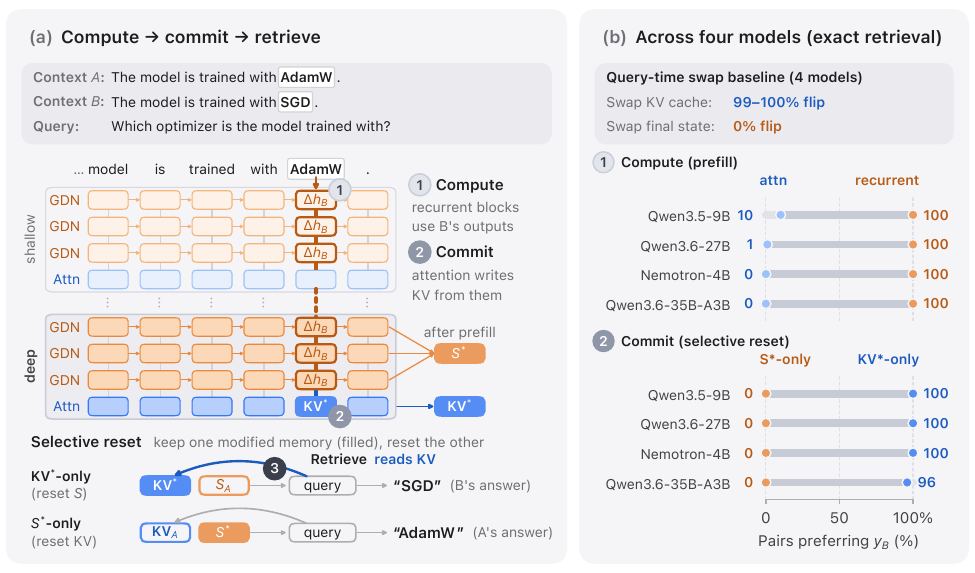}
\caption{Recurrent computation reaches the answer through the KV cache. \textbf{(a)}~The \emph{compute} $\to$ \emph{commit} $\to$ \emph{retrieve} pathway on an AdamW/SGD context pair ($A/B$, shared query): (1)~replacing recurrent-block updates with $B$'s ($\Delta h_B$) during prefill alters downstream representations; (2)~attention layers commit those updates into $\mathrm{KV}^{\ast}$; (3)~the query retrieves the answer from $\mathrm{KV}^{\ast}$. In the selective reset at the bottom, keeping $\mathrm{KV}^{\ast}$ flips the answer to $y_B$, whereas keeping $S^{\ast}$ returns $y_A$. \textbf{(b)}~Exact retrieval across four hybrid models: Query-time state swaps flip no answers; however, recurrent prefill reverses 100\% of answers and $\mathrm{KV}^{\ast}$-only preserves 96-100\%, versus 0\% for $S^{\ast}$-only (pair counts in Appendix~\ref{app:crossarch}).}
\label{fig:lifecycle}
\end{figure}

This sequential coupling creates an apparent contrast. A natural way to test which memory controls recall is to swap the finished KV cache or final recurrent state between two contexts right before the query~\citep{afendulev2026attention}. We test four hybrid models spanning GDN, Mamba-2, dense, and mixture-of-experts (MoE) architectures on exact retrieval. Swapping the final recurrent state flips none of the answers, whereas swapping the KV cache flips 99-100\% (Fig.~\ref{fig:lifecycle}b, top). Attention memory carries the recalled content at query time, consistent with~\citep{afendulev2026attention}. However, replacing recurrent-block contributions during \emph{prefill} flips 100\% of answers across all four models, compared with at most 10\% for attention blocks. The two results do not conflict: A query-time swap measures only what the final state still holds, missing what recurrent computation already wrote into the KV cache along the way. We show that hybrid models answer queries through a \emph{compute-commit-retrieve} pathway: Recurrent blocks compute answer-relevant updates during prefill, downstream attention layers commit those updates into the KV cache, and the query retrieves the answer from attention memory.

We trace this pathway across the prefill/query boundary (Fig.~\ref{fig:lifecycle}a). We process a base context $A$ and replace recurrent-block contributions during prefill with those from a counterfactual context $B$ that specifies a different answer. Downstream layers then recompute both memories $(\mathrm{KV}^{\ast}, S^{\ast})$. We selectively reset one memory back to $A$ before running the shared query. The evidence organizes around the three stages as follows:
\begin{itemize}[leftmargin=1.4em,itemsep=1pt,topsep=3pt]
\item \textbf{Compute.} Replacing recurrent-block contributions during prefill reverses answer preference in 100\% of exact-retrieval pairs across all four models, as well as in state tracking and arithmetic on Qwen3.5-9B. Replacing attention-block contributions reverses at most 10\%, even under depth- and count-matched controls on Qwen3.5-9B.
\item \textbf{Commit.} After recurrent prefill, keeping only $\mathrm{KV}^{\ast}$ with the state reset to $S_A$ preserves 70-93\% of the answer-margin shift and 96-100\% of source preferences across all four models. Keeping only $S^{\ast}$ with the cache reset to $\mathrm{KV}_A$ returns every pair to the base answer. Layerwise, position-level, and head-level interventions locate this KV-carried shift at the evidence token, inside the value vectors of a few KV heads in the deepest attention layers.
\item \textbf{Retrieve.} The query reads the answer from attention memory, as the KV-cache swaps show. Under two competing facts, the query also resolves which label belongs to which entity during this read. The binding signal lies in KV entries at each entity name, or at the next token in Nemotron-4B via its short causal convolution; almost none lies at the label tokens or in the final state. In contrast, the final state can hold information that the query does not read. Linear probes decode isolated labels from recurrent matrix states with 100\% accuracy even when swapping those states does not flip the answer. However, they struggle under competing bindings.
\end{itemize}
This pathway is not an artifact of single-token prompts. It extends to 8k-token contexts in all four checkpoints and persists through complete generated outputs on SQuAD passages~\citep{rajpurkar2016squad}, multi-step reasoning chains, multi-turn dialogue corrections, and 200-word biographies.

Knowing where recurrent computation lands also yields a direct practical benefit for cache management. Editing a cached passage typically forces full re-prefill from the edit point onward~\citep{pan2025marconi}, because a hybrid model's recurrent matrix state cannot be rolled back to an arbitrary token. Our findings predict that only the KV entries at the edited tokens and the next token need to be refreshed. Overwriting only those KV entries recovers 84-93\% of complete edited SQuAD answers in offline accuracy tests across all four models, versus 0\% at random positions. This edit recomputes a median of four tokens instead of about 100 while leaving the stale recurrent state untouched. Similarly, 2-bit (INT2) KV quantization degrades accuracy more in the deepest four attention layers than in all shallower layers combined in every Qwen checkpoint, consistent with the depth sweep. More broadly, evaluating a memory in a multi-memory model requires tracing what it writes into downstream caches during prefill, not only what it holds at query time.

%% file: sections/related_work.tex
\section{Related work}

\paragraph{Hybrid architectures, recall, and cache reuse.}
Hybrid language models pair attention with linear-time recurrence to balance recall fidelity against memory cost. Qwen3.5 and Qwen3.6 use GDN for their recurrent layers~\citep{yang2025gated,qwen3.5,qwen3.6-27b,qwen3.6-35b-a3b}, whereas Jamba, Nemotron-H, and Falcon-H1 interleave attention with Mamba-style recurrence~\citep{lieber2024jamba,dao2024mamba2,nvidia2025nemotronh,falcon2025h1}. Associative-recall studies clarify why both mechanisms coexist: Fixed-size recurrent states compress history under bounded capacity, whereas token-addressable attention provides exact lookup~\citep{arora2023zoology,arora2024simple,jelassi2024repeat}. From a systems angle, KV-cache compression asks which entries can be pruned or quantized without hurting generation~\citep{zhang2023h2o,xiao2024streamingllm,li2024snapkv,liu2024kivi}. Prefix-caching systems note that hybrid recurrent states cannot be rolled back to an arbitrary edit point~\citep{pan2025marconi} and chunk-fusion methods in Transformers recompute a small subset of KV entries when merging cached blocks~\citep{yao2025cacheblend}. Our mechanistic map connects these lines of work by showing how recurrent prefill writes retrievable content into specific positions and deep value vectors of the KV cache.

\paragraph{Causal localization and interchange interventions.}
Causal tracing and path patching locate answer-relevant computation across layers and positions in Transformers and recurrent models~\citep{meng2022locating,wang2023ioi,goldowsky2023localizing,sharma2024locating,arora2025mechanistic}. Retrieval-head analyses isolate specialized attention circuits~\citep{wu2025retrieval} and component ablations measure coarse behavioral roles in hybrid models~\citep{borobia2026component}. We replace activations with those computed on valid counterfactual inputs rather than arbitrary noise, following interchange-based causal abstraction~\citep{geiger2021causal,geiger2024finding}. Our two-stage design replaces block contributions during prefill and then selectively keeps one recomputed memory before the query. We also pair answer-margin ratios with preference flips, exact match (EM) on generation, and matched-control baselines, in line with activation-patching best practices~\citep{zhang2024towards,vaidyanathan2026curse}.

\paragraph{Entity-label binding and arithmetic circuits.}
In pure Transformers, entity-attribute bindings are represented via binding ID vectors at both entity and attribute positions~\citep{feng2024bind} and retrieved at query time through lookback mechanisms~\citep{prakash2025lookbacks}. We find a sharper asymmetry in hybrid models: KV entries at the label tokens carry almost none of the binding signal, which instead sits at or immediately after each entity token. Similarly, arithmetic studies in Transformers report that attention routes operands to the final token, where feed-forward network (FFN) or heuristic units compute the sum~\citep{stolfo2023mechanistic,nikankin2025arithmetic}. Our position controls find little stored at the second operand, where the sum could first be formed (Appendix~\ref{app:arith-position}).

\paragraph{Closest prior work.}
Two recent studies are closest to our questions. \citep{li2026models} shows that in Transformers prefill commits intermediate conclusions from an earlier input field into the KV entries of later tokens. Thus, refreshing only the edited field fails unless later tokens are recomputed. Our two-hop control (Appendix~\ref{app:longctx}) finds a related later-write effect in hybrid models when a fact follows an earlier mention of its entity. Their study examines pure attention caches and, therefore, does not address the division of labor between two memory types. Most directly, \citet{afendulev2026attention} evaluate hybrid models by keeping, dropping, or swapping the finished KV cache or recurrent state at the prefill/query boundary, finding that attention carries recalled items whereas recurrence controls response mode. Boundary interventions act only on finished caches. We instead intervene inside prefill and selectively reset each memory afterward, showing that weak final-state swaps can coexist with strong recurrent computation because recurrence acts through the KV cache.

%% file: sections/method.tex
\section{Tracing computation into memory}
\label{sec:method}

\paragraph{Models and paired contexts.}
Our primary model is Qwen3.5-9B, which has eight macro-blocks, each containing three GDN layers followed by one attention layer. Attention layers maintain token-level KV entries, whereas recurrent layers maintain both a short causal convolution state (kernel size 4) and a fixed-size matrix state. We also evaluate Qwen3.6-27B, Qwen3.6-35B-A3B, and Nemotron-3-Nano-4B (abbreviated Nemotron-4B) to test generality across recurrent mechanisms and FFN designs, spanning GDN, Mamba-2, dense, and MoE variants (Appendix~\ref{app:repro}). Appendix~\ref{app:nemotron30b} reports a fifth checkpoint, Nemotron-3-Nano-30B-A3B (Nemotron-30B). Where unambiguous, we shorten the Qwen checkpoints to 9B, 27B, and 35B-A3B.

Fig.~\ref{fig:task-examples} illustrates our four synthetic task types and SQuAD question answering. Each synthetic item pairs equal-length base ($A$) and source ($B$) contexts that share a query but differ in answer-relevant content, yielding distinct single-token answers $y_A$ and $y_B$. The same model processes $B$ to supply counterfactual activations or caches. We generate 300 candidate pairs per synthetic task and retain those where both clean runs clearly favor their respective correct answers over the alternative (Appendix~\ref{app:data}).

\begin{figure}[!htbp]
\centering
\input{sections/task_examples.tex}\par\vspace{5pt}
\input{sections/squad_example.tex}
\caption{Example contexts, queries, and answers for the four synthetic task types (top) and SQuAD complete-answer generation (bottom). In each synthetic pair, $A$ and $B$ share the query and differ only in answer-relevant content; Appendix~\ref{app:data} lists the full templates.}
\label{fig:task-examples}
\end{figure}

\paragraph{The prefill/query boundary and evaluation metrics.}
The model first reads the context without the query. We then intervene on the cached memories and run the shared query to measure answer-position logits. Recurrent state replacements always include both the convolution and matrix states. Swaps change only the cached context, leaving the query, token positions, and model weights intact.

For any cache pair $(\mathrm{KV}, S)$, we track two behavioral outcomes:
\begin{itemize}[leftmargin=1.4em,itemsep=1pt,topsep=2pt]
\item \textbf{Answer-logit margin (answer margin):} $m(\mathrm{KV}, S) = \mathrm{logit}(y_A \mid \mathrm{KV}, S) - \mathrm{logit}(y_B \mid \mathrm{KV}, S)$, which is positive when the model favors $y_A$ over $y_B$. We write $m_A = m(\mathrm{KV}_A, S_A)$ and $m_B = m(\mathrm{KV}_B, S_B)$ for the clean runs.
\item \textbf{Preference flip and top-1 accuracy:} A pair \emph{flips} when the preference between $y_A$ and $y_B$ reverses ($m < 0$). A stricter \emph{global top-1} outcome requires $y_B$ to receive the highest logit across the full vocabulary.
\end{itemize}

\paragraph{Query-time cache swap (Retrieve).}
We cross the clean KV caches and recurrent states from $A$ and $B$ to form $(\mathrm{KV}_i, S_j)$ ($i, j \in \{A, B\}$), testing which finished memory governs the answer after prefill. Relative to the clean run $(\mathrm{KV}_A, S_A)$, the KV-cache swap $(\mathrm{KV}_B, S_A)$ measures the effect of the finished KV cache with the recurrent state fixed. Symmetrically, the state swap $(\mathrm{KV}_A, S_B)$ measures the effect of the final state with the KV cache fixed. Appendix~\ref{app:metrics} reports the full factorial decomposition ($\Ekv$, $\Es$, interaction $I$, and relative KV dominance $O$).

\paragraph{Prefill block substitution (Compute).}
We intervene inside the first $d$ macro-blocks, using all eight in the main experiment, while processing $A$ to test whether recurrent prefill affects the answer through downstream memories. Each individual recurrent or attention block maps residual input $h^{\mathrm{in}}$ to $h^{\mathrm{out}}$. We record $\Delta h_B = h_B^{\mathrm{out}} - h_B^{\mathrm{in}}$ from the clean $B$ run and replace the block's output in $A$ with $h_A^{\mathrm{in}} + \Delta h_B$, preserving the incoming residual stream. We intervene on recurrent and attention blocks in separate runs. Each targeted layer still writes its own cache from the input it receives, including earlier replacements, while passing the counterfactual update downstream so that later layers can recompute from it. Position-restricted variants replace contributions, or install KV entries, only at selected token positions while leaving all other positions unchanged.

Each Qwen block includes its FFN sublayer; hence, attribution is at the block level. Replacing only the recurrent mixer or only the FFN sublayer of the recurrent blocks moves the exact-retrieval margin by 19.2 and 19.8 logits, against 19.9 for the whole block (Appendix~\ref{app:controls}). The Qwen tests, therefore, do not isolate the mixer. Nemotron-4B shows the same split even though its FFN layers sit outside the recurrent blocks and are not replaced (Section~\ref{sec:recur}). A recurrent prefill intervention leaves the model with a modified KV cache and a modified recurrent state, denoted $(\mathrm{KV}^\ast, S^\ast)$.

\paragraph{Post-prefill selective reset (Commit).}
We start from $(\mathrm{KV}^\ast, S^\ast)$ and reset one memory back to its clean $A$ value before running the query, testing whether attention memory committed the recurrent prefill shift:
\begin{itemize}[leftmargin=1.4em,itemsep=1pt,topsep=2pt]
\item \textbf{$\mathrm{KV}^\ast$-only} keeps the modified KV cache and resets the recurrent state, resulting in $(\mathrm{KV}^\ast, S_A)$. Survival of the $B$ preference here implies that later attention layers commit the recurrent change into the KV cache.
\item \textbf{$S^\ast$-only} keeps the modified recurrent state and resets the KV cache, resulting in $(\mathrm{KV}_A, S^\ast)$. Survival here implies that the recurrent state carries the change directly.
\end{itemize}
We quantify how much of the total prefill shift survives in each memory via the KV retention ratio, $C_{\mathrm{KV}}$, and the state retention ratio, $R_S$:
\begin{equation*}
C_{\mathrm{KV}} = \frac{\mathbb{E}[m_A - m(\mathrm{KV}^\ast, S_A)]}{\mathbb{E}[m_A - m(\mathrm{KV}^\ast, S^\ast)]},
\qquad
R_S = \frac{\mathbb{E}[m_A - m(\mathrm{KV}_A, S^\ast)]}{\mathbb{E}[m_A - m(\mathrm{KV}^\ast, S^\ast)]}.
\end{equation*}
We refer to the numerator $\mathbb{E}[m_A - m(\mathrm{KV}^\ast, S_A)]$ as the \emph{$\mathrm{KV}^\ast$-only effect}. These ratios compare mean answer-margin shifts rather than bits of stored information; Appendix~\ref{app:metrics} presents the full decomposition that relates $C_{\mathrm{KV}} + R_S$ to the post-prefill interaction term.

\paragraph{Controls.}
Replacing $A$'s own block contributions is the no-op control: Answer margins change by at most 0.1875 logits on 9B and 0.125 on 27B, with $n=240$ pairs per checkpoint (Appendix~\ref{app:repro}). Replacing $B$'s contributions with equal-norm noise never makes $y_B$ the global top-1 token on exact retrieval. By contrast, $B$'s contributions make $y_B$ top-1 in 76\% of pairs and a third source $C$ makes $y_C$ top-1 in 88\%. Continuous effects use pair-level bootstrap intervals and proportions use Wilson intervals. Implementation checks and boundary validations are detailed in Appendices~\ref{app:repro} and~\ref{app:controls}.

%% file: sections/task_examples.tex
\begingroup
\definecolor{cardink}{HTML}{1D1D1F}
\definecolor{cardmuted}{HTML}{6E6E73}
\definecolor{retbg}{HTML}{F5F5F7}\definecolor{retacc}{HTML}{1D1D1F}
\definecolor{insbg}{HTML}{F5F5F7}\definecolor{insacc}{HTML}{1D1D1F}
\definecolor{stbg}{HTML}{F5F5F7}\definecolor{stacc}{HTML}{1D1D1F}
\definecolor{arbg}{HTML}{F5F5F7}\definecolor{aracc}{HTML}{1D1D1F}
\newcommand{\taskexample}[7]{%
  \begin{tikzpicture}[baseline=(card.north)]
  \node (card) [fill=#1,rounded corners=6pt,inner sep=7pt,outer sep=0pt] {%
    \begin{minipage}[t][#3][t]{\dimexpr0.488\linewidth-14pt\relax}
    \sffamily\footnotesize\raggedright\color{cardink}\linespread{1.14}\selectfont
    {\bfseries\color{#2} #4}\par\vspace{3pt}
    {\color{cardmuted}\textit{Context:}} #5\par\vspace{2pt}
    {\color{cardmuted}\textit{Query:}} #6\par\vspace{2pt}
    {\color{cardmuted}\textit{Answer:}} {\bfseries #7}
    \end{minipage}%
  };
  \end{tikzpicture}%
}
\noindent
\taskexample{retbg}{retacc}{48pt}{Exact retrieval}{The access label assigned to Nira is dax.}{The access label assigned to Nira is}{dax}\hfill
\taskexample{insbg}{insacc}{48pt}{Instruction following}{For the final question, output only the label dax.}{What label should be returned? The label is}{dax}
\par\vspace{5pt}\noindent
\taskexample{stbg}{stacc}{58pt}{State tracking}{Slot one holds dax. Slot two holds quo. The two slots are swapped.}{Slot one now holds}{quo}\hfill
\taskexample{arbg}{aracc}{58pt}{Arithmetic}{The first number is two. The second number is three.}{The sum of the two numbers is}{five}
\endgroup

%% file: sections/squad_example.tex
\begingroup
\definecolor{sqbg}{HTML}{F5F5F7}
\definecolor{sqacc}{HTML}{1D1D1F}
\definecolor{cardink}{HTML}{1D1D1F}
\definecolor{cardmuted}{HTML}{6E6E73}
\noindent
\begin{tikzpicture}
\node [fill=sqbg,rounded corners=6pt,inner sep=7pt,outer sep=0pt] {%
  \begin{minipage}{\dimexpr\linewidth-14pt\relax}
  \sffamily\footnotesize\raggedright\color{cardink}\linespread{1.14}\selectfont
  {\bfseries\color{sqacc} SQuAD: complete-answer generation}\par\vspace{3pt}
  {\color{cardmuted}\textit{Context:}} Beyonc\'e names Michael Jackson as her major musical influence.\par\vspace{2pt}
  {\color{cardmuted}\textit{Query:}} Who influenced Beyonce?\par\vspace{2pt}
  {\color{cardmuted}\textit{Answer:}} {\bfseries Michael Jackson}
  \end{minipage}%
};
\end{tikzpicture}
\endgroup

%% file: sections/results.tex
\section{Tracing the pathway from recurrence to KV cache}
\label{sec:experiments}

We present five results in Figs.~\ref{fig:three-tests}-\ref{fig:apply}. First, we resolve the apparent contrast between weak final-state swaps and active recurrent computation during prefill (Section~\ref{sec:retrieve}). We then locate where the KV-carried change is stored (Section~\ref{sec:localize}), examine how competing facts are bound at read time, and why decodable states need not control the answer (Section~\ref{sec:readtime}). Next, we test generality across architectures, long contexts, and complete generated outputs (Section~\ref{sec:recur}). Finally, we show how this localization map guides local cache editing and layerwise quantization (Section~\ref{sec:apply}). Complete tables, intervals, and controls appear in the appendices.

\subsection{Final-state swaps miss what recurrence writes into the KV cache}
\label{sec:retrieve}\label{sec:write}\label{sec:mediation}

\begin{figure}[t]
\centering
\includegraphics[width=\textwidth]{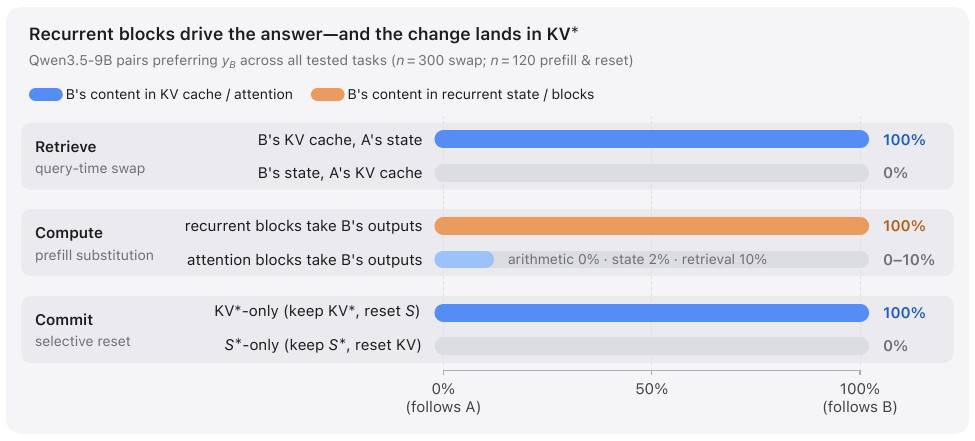}
\caption{Three diagnostic tests on Qwen3.5-9B. Each row reports the percentage of pairs whose answer preference follows the source context $B$ across tested tasks: exact retrieval, state tracking, arithmetic, and, in \emph{Retrieve}, instruction following. Blue rows direct $B$'s content into the KV cache or attention blocks; orange rows direct it into the recurrent state or recurrent blocks. \emph{Retrieve} swaps one finished memory at query time ($n=300$ pairs per task). \emph{Compute} replaces $B$'s block contributions across all eight macro-blocks during $A$'s prefill. \emph{Commit} selectively keeps one modified memory ($\mathrm{KV}^\ast$-only or $S^\ast$-only) after recurrent prefill ($n=120$ pairs per task in both). Recurrent blocks change the answer. The KV cache carries that change to the query.}
\label{fig:three-tests}
\end{figure}

Fig.~\ref{fig:three-tests} runs the three diagnostic tests of Section~\ref{sec:method} on Qwen3.5-9B.
In the query-time swap test (\emph{Retrieve}), replacing the full KV cache reverses answer preference in all 300 pairs of every task, whereas replacing the complete recurrent state reverses none (Appendix Table~\ref{tab:main}). The KV-cache effect exceeds the state effect in every individual pair. No single attention layer controls the answer on its own, though swapping the deepest four attention layers suffices to reverse every exact-retrieval pair (Appendix~\ref{app:controls}).

The prefill substitution test (\emph{Compute}) shows why the query-time state swap is misleading. Replacing $B$'s recurrent-block contributions during $A$'s prefill reverses answer preference in every pair across all tested tasks, whereas replacing attention-block contributions reverses at most 10\%. This asymmetry holds when the first macro-block is left clean and when layer counts between recurrent and attention blocks are matched (Appendix Fig.~\ref{fig:matched-controls}). Moreover, replacing contributions with a third source $C$ redirects the answer to $y_C$ rather than disrupting recall. Within recurrent blocks, the mixer and the FFN sublayer transfer the effect on their own (Appendix~\ref{app:controls}).

The selective-reset test (\emph{Commit}) traces where that recurrent prefill shift lands. Keeping only the modified KV cache, with the state reset to $S_A$ ($\mathrm{KV}^\ast$-only), preserves $B$'s answer in every pair. Keeping only the modified state, with the cache reset to $\mathrm{KV}_A$ ($S^\ast$-only), returns every pair to $A$'s answer (Appendix Table~\ref{tab:mediation}). Recurrent computation, therefore, reaches the query through KV entries written downstream by attention layers. A swapped final state cannot go back and trigger these writes. Installing $B$'s state after $A$'s prefix and keeping only the KV entries it writes for an answer-free suffix leaves the base answer intact in every pair (Appendix~\ref{app:state-suffix}).

\subsection{The effect sits at the evidence token, in the values of a few deep attention heads}
\label{sec:localize}

\begin{figure}[t]
\centering
\includegraphics[width=\textwidth]{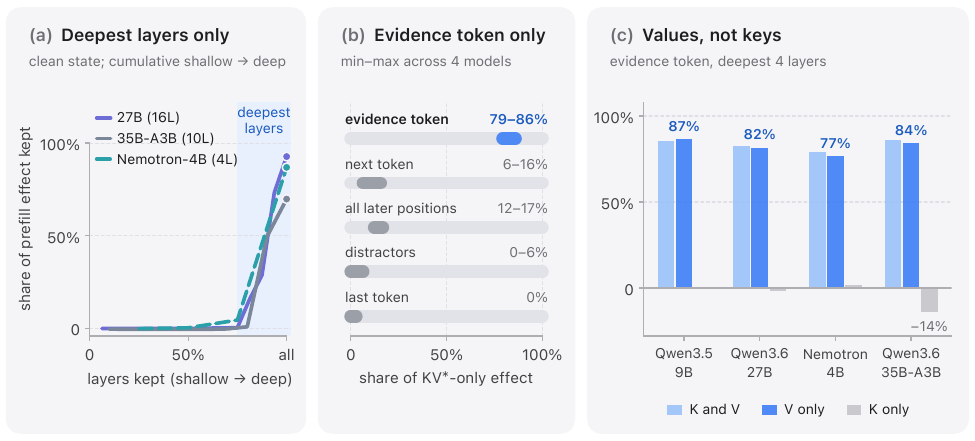}
\caption{Where the recurrent-prefill effect is stored in exact retrieval. \textbf{(a)}~Under $\mathrm{KV}^\ast$-only (resetting state to $S_A$), modified KV entries are kept only in the first $\ell$ attention layers across three checkpoints; recovery stays near zero until the deepest layers are included (points show mean per-pair recovery, unlike ratio-of-means $C_{\mathrm{KV}}$; $n=100$ pairs per Qwen model and 60 for Nemotron-4B; pointwise intervals in Appendix Table~\ref{tab:kv-depth-intervals}). \textbf{(b)}~Modified KV entries installed at a single position set, with clean state $S_A$, as a fraction of the full $\mathrm{KV}^\ast$-only effect; range pills span the min-max interval across all four checkpoints ($n=100$ pairs per model, three distractor facts after the target). \textbf{(c)}~Same comparison at the evidence token in the deepest four attention layers when installing keys and values, values only (printed), or keys only across four checkpoints.}
\label{fig:localization}\label{fig:depth}
\end{figure}

We next ask where inside the KV cache the recurrent-prefill effect is stored. The effect concentrates in specific layers, positions, and heads rather than spreading uniformly across the cache (Fig.~\ref{fig:localization}).

\paragraph{Depth.}
Keeping modified KV entries only in the first 12 of Qwen3.6-27B's 16 attention layers recovers almost none of the effect; adding the final four layers recovers nearly all of it (Fig.~\ref{fig:localization}a). Qwen3.6-35B-A3B and Nemotron-4B likewise recover the effect only once their final one or two attention layers are included. These cumulative sweeps reflect the joint contribution of the deepest layers, because layers interact across depth.

\paragraph{Token position.}
Installing modified KV entries solely at the evidence token, where $A$ and $B$ differ, with clean state $S_A$ accounts for 79-86\% of the full $\mathrm{KV}^\ast$-only effect across all four checkpoints (Fig.~\ref{fig:localization}b). By contrast, all subsequent positions combined account for 12-17\%, the distractor facts at most 6\%, and the final token nothing (Appendix~\ref{app:position}). This spatial concentration persists at long context lengths. When the target fact sits at the start of a 2k-8k-token context in Qwen3.5-9B, 27B, and 35B-A3B, $C_{\mathrm{KV}}$ matches its short-context value and the evidence token alone accounts for 68-91\% of the $\mathrm{KV}^\ast$-only effect. In Nemotron-4B, $C_{\mathrm{KV}}$ likewise stays at 0.89-0.91 across 2k-8k tokens (Appendix~\ref{app:longctx}).

\paragraph{Values vs.\ keys, and individual heads.}
Installing modified value vectors alone at the evidence token in the deepest four attention layers recovers roughly as much as installing both keys and values, whereas installing keys alone recovers none, ranging from $-0.14$ to 0.02 (Fig.~\ref{fig:localization}c). Attention keys already point to the right evidence position because $A$ and $B$ share identical prompt phrasing; recurrent computation alters the content stored in the value vectors. Just four KV heads in Qwen3.5-9B, ranked on one half of the pairs and evaluated on the other, recover 85\% of the all-head effect, compared with 22\% for four random heads (Appendix~\ref{app:heads}).

\subsection{Bindings are resolved at read time and decodable state need not control the answer}
\label{sec:readtime}\label{sec:state-info}

\begin{figure}[t]
\centering
\includegraphics[width=\textwidth]{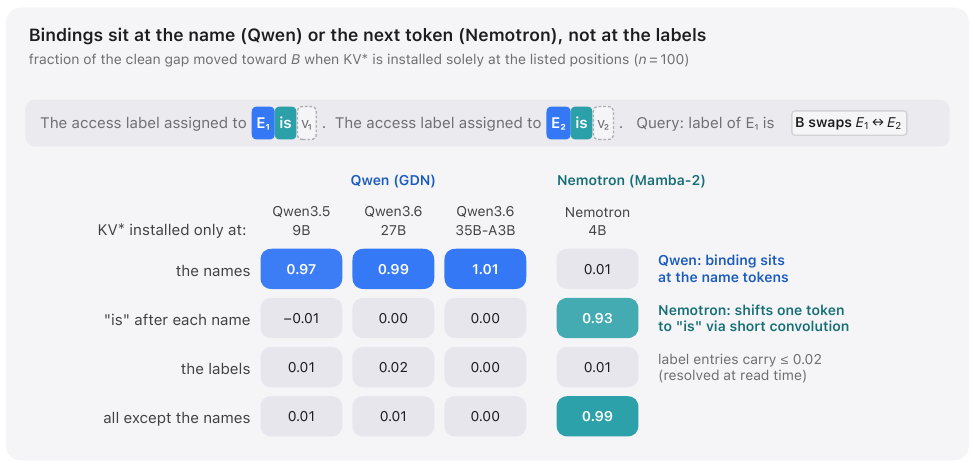}
\caption{Swapped-binding test: Fraction of the clean gap shifted toward $B$ when modified KV entries from recurrent prefill are installed solely at the listed positions, with clean state $S_A$ ($n=100$ pairs per checkpoint; 95\% bootstrap half-widths at most 0.03). Top: the two competing facts; $B$ swaps only the names $E_1$ and $E_2$. Values slightly above 1 occur because the metric is a ratio of means (Appendix~\ref{app:metrics}). Appendix~\ref{app:binding} reports all swap, prefill, and selective-reset conditions.}
\label{fig:binding}
\end{figure}

In exact retrieval, the evidence token is itself the answer. What happens when a context contains two competing facts and the model must track \emph{which entity is paired with which label}? Does recurrent prefill write the entity into the KV entries of its label tokens, or into the recurrent state?

Each context presents two facts in the model's native chat template: ``The access label assigned to $E_1$ is $v_1$. The access label assigned to $E_2$ is $v_2$.'' The query asks for the label of $E_1$. Context $B$ swaps only the two single-token names, $E_1$ and $E_2$, leaving both label tokens, $v_1$ and $v_2$, identical and in the exact same positions. If recurrent blocks bound each name to its label during prefill, the modified KV entries at the label tokens would carry that binding. We retain 100 pairs per checkpoint with clean margins above three logits and measure the fraction of the clean gap that moved toward $B$ (Appendix~\ref{app:binding}).

Full KV-cache swaps reverse every pair across all four checkpoints, final-state swaps reverse none, and $\mathrm{KV}^\ast$-only moves the full clean gap of 1.00. Modified KV entries at the label tokens move at most 0.02 of the gap (Fig.~\ref{fig:binding}): Label positions do not record which entity precedes them. Instead, the binding sits where each entity is introduced. Modified KV entries at the two name tokens alone move 0.97-1.01 of the gap in the three Qwen checkpoints. In Nemotron-4B, the short causal convolution shifts the name representation one token later into the KV cache, as verified by splitting prefill right after the name (Appendix~\ref{app:carry}). Modified KV entries at the ``is'' tokens immediately following each name, therefore, move 0.93 of the gap. Replacing recurrent contributions solely at the names in Qwen or at ``is'' in Nemotron-4B reverses every pair, whereas replacing attention contributions there moves at most 0.12. Prefill, therefore, marks each entity's KV slot. The entity-label binding is resolved only when the query reads the cache.

\paragraph{State decodability vs.\ answer control.}
One might still wonder whether the recurrent matrix state encodes these labels even when swapping that state fails to flip the answer. Linear classifiers evaluated on held-out entities recover isolated labels with 100\% accuracy from the post-prefill recurrent matrix states of Qwen3.6-27B and 35B-A3B, compared with near-chance accuracy on shuffled-label controls (Appendix~\ref{app:probe}). Swapping the final state reverses no exact-retrieval pair in either checkpoint. On 35B-A3B, it still moves the answer margin by 6.8 logits on average, against 15.5 for the KV-cache swap (Appendix~\ref{app:crossarch}). Moreover, once competing facts are present, linear probes struggle to identify which label is bound to the queried entity (Appendix~\ref{app:probe}), matching the swapped-binding result where final-state swaps move none of the gap. Decodable information in the recurrent state, therefore, does not imply causal control over the retrieved answer.

\subsection{The pathway holds across models, answer types, and context lengths}
\label{sec:recur}\label{sec:controls}

\begin{figure}[t]
\centering
\includegraphics[width=\textwidth]{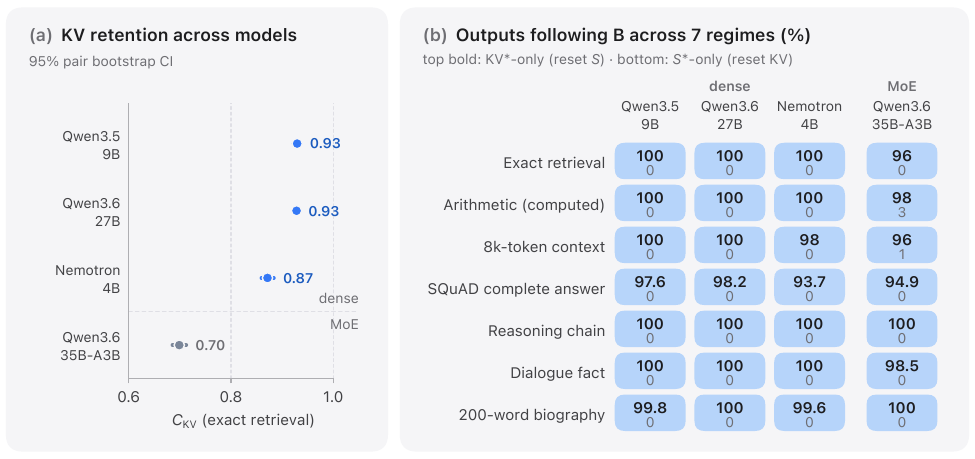}
\caption{Generality across checkpoints and tasks. \textbf{(a)}~KV retention ratio $C_{\mathrm{KV}}$ in exact retrieval with 95\% pair-level bootstrap intervals (Appendix Table~\ref{tab:retention-ci}; 27B and 35B-A3B from a rerun on the same pairs). \textbf{(b)}~Percentage of outputs following $B$ after recurrent prefill under $\mathrm{KV}^\ast$-only (bold, state reset) or $S^\ast$-only (small, KV reset). Retrieval, arithmetic, and 8k rows score answer preference; SQuAD, reasoning, and dialogue score EM of the complete generated answer; biographies score the share of mentioned attributes from $B$. Sample counts and intervals are presented in Appendix Table~\ref{tab:lifecycle-arch-main} and Appendices~\ref{app:controls} (arithmetic), \ref{app:longctx}, \ref{app:multitoken}, and~\ref{app:generation}.}
\label{fig:generality}
\end{figure}

The \emph{compute-commit-retrieve} pathway generalizes across recurrent families, model scales, and harder generation regimes (Fig.~\ref{fig:generality}). $\mathrm{KV}^\ast$-only preserves $C_{\mathrm{KV}}=0.70$-0.93 of the recurrent-prefill margin shift on exact retrieval across all four checkpoints (Fig.~\ref{fig:generality}a; Appendix Table~\ref{tab:lifecycle-arch-main}). The three dense checkpoints retain 0.87-0.93 and their 95\% intervals do not overlap that of the MoE checkpoint at 0.70, where the final recurrent state maintains a larger share of the effect. However, training recipe and active capacity remain confounded with the FFN type (Appendix~\ref{app:crossarch}). Nemotron-4B uses Mamba-2 rather than GDN~\citep{nvidia2026nemotronnano,nvidia2025nemotronh} and yields the same split with its separate FFN layers not replaced. The pretrained-only Qwen3.5-9B-Base also reproduces all three diagnostic tests on exact retrieval (Appendix~\ref{app:controls}).

We test four broader regimes to rule out single-token copying or short-context artifacts (Fig.~\ref{fig:generality}b):
\begin{itemize}[leftmargin=1.4em,itemsep=1pt,topsep=2pt]
\item \textbf{Computed answers absent from the prompt:} one-digit arithmetic, where the model must compute the sum from two operands.
\item \textbf{Long contexts and earlier dialogue turns:} facts placed at the beginning of 8k tokens of competing facts, and facts or corrections stated two or eight turns before the question in a dialogue.
\item \textbf{Multi-token passages:} complete answers across 200 paired SQuAD passages with equal-length substitutions of 2-5-token proper names~\citep{rajpurkar2016squad,rajpurkar2018know}.
\item \textbf{Long-form generation:} word problems requiring three- to four-step reasoning chains and 200-word biographies incorporating five profile attributes (Appendix~\ref{app:generation}).
\end{itemize}
$\mathrm{KV}^\ast$-only shifts 93.7-100\% of outputs to $B$ in every tested setting and checkpoint, whereas $S^\ast$-only shifts at most 3\%. A fifth checkpoint, Nemotron-30B (Mamba-2, MoE), shows the same split but transfers less completely through the KV cache alone (Section~\ref{sec:pipeline}; Appendix~\ref{app:nemotron30b}).

\subsection{The localization map guides local cache editing and layerwise quantization}
\label{sec:apply}

\begin{figure}[t]
\centering
\includegraphics[width=\textwidth]{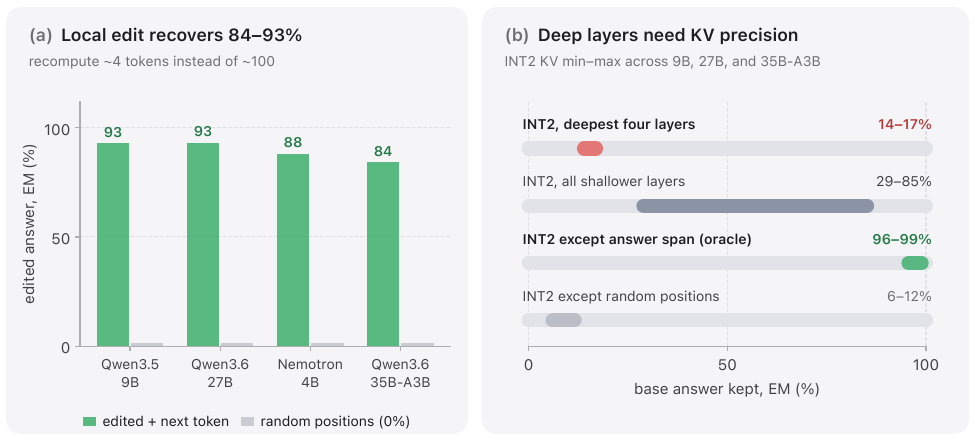}
\caption{Cache operations guided by the localization map on SQuAD passages. \textbf{(a)}~Complete edited-answer EM on clean-correct pairs (both $A$ and $B$ clean-correct; $n=158$-172 pairs per checkpoint) after overwriting only the KV entries of the edited name and the next token with $B$'s entries (keeping $A$'s stale recurrent state), versus overwriting the same number of random positions. \textbf{(b)}~Base-answer EM on base-correct passages (clean $A$ correct; $n=180$-183 passages per checkpoint) when KV entries are quantized to grouped INT2 in the listed layers, or everywhere except the listed positions; the answer-span row uses the known answer location as an oracle upper bound. Appendix Tables~\ref{tab:edit-all} and~\ref{tab:quant-all} present all conditions, including fresh-state edits, deepest-four-layer edits, INT3, and separate key/value quantization.}
\label{fig:apply}
\end{figure}

Content and entity-label bindings land in KV entries at or immediately after source tokens, primarily in deep attention layers. This localization map suggests two direct cache applications, which we test on fixed SQuAD pairs by scoring complete generated answers (Appendix~\ref{app:apply}).

\paragraph{Local editing without full re-prefill.}
Suppose a cached passage $A$ is updated to $B$ by editing one proper name. Standard serving pipelines must re-prefill every token from the edit onward, because a hybrid model's recurrent state cannot be rolled back to an arbitrary edit point~\citep{pan2025marconi}. A local edit guided by our map instead recomputes only the edited name tokens and the next token from the prefix state checkpointed at the edit point. It overwrites their KV entries with $B$'s and keeps all later KV entries and $A$'s stale recurrent state untouched. Including the next token accounts for Nemotron-4B's one-token shift (Section~\ref{sec:readtime}). In the binding test, overwriting the names alone moves 0.01 of the gap in Nemotron-4B, whereas overwriting the names plus the next token moves 0.98-1.00 across all four checkpoints. On multi-token SQuAD names, that extra token adds about four percentage points in Nemotron-4B (Appendix~\ref{app:apply}). This local edit recomputes a median of four tokens instead of about 100 and produces the complete edited answer in 84-93\% of clean-correct pairs across all four checkpoints, versus 0\% for overwriting random later positions (Fig.~\ref{fig:apply}a).

\paragraph{Allocating KV precision by layer.}
We next quantize the clean KV cache of $A$ to grouped INT2, using per-token absmax over the head dimension, while keeping the recurrent state in bfloat16 (BF16) across the three Qwen checkpoints (Fig.~\ref{fig:apply}b). Quantizing only the deepest four attention layers drops EM to 14-17\%, consistent with our depth sweep. This drop is larger in every checkpoint than quantizing all shallower attention layers combined, which leaves 29-85\% EM; the closest gap is in 27B at 16.7\% versus 28.9\%. Keeping only the known answer span in BF16 while quantizing the rest of the cache to INT2 preserves 96-99\% EM, versus 6-12\% when protecting random positions. This oracle check confirms where answer precision concentrates rather than serving as a deployable online policy (Appendix~\ref{app:apply}).

%% file: sections/discussion.tex
\section{Discussion}
\label{sec:pipeline}

\paragraph{Stored information, answer readout, and later writes.}
Linear probing, answer generation, and downstream KV writes read the recurrent state in different ways. Hence, information decodable by a probe need not govern either the answer or future cache entries. This distinction reconciles our positive prefill results with the negative suffix-transfer control (Appendix~\ref{app:state-suffix}). Replacing recurrent computation \emph{during} prefill alters the representations from which attention writes its KV cache. By contrast, swapping the final state \emph{after} prefill does not change existing KV entries and rarely alters entries written for a subsequent answer-free suffix. Likewise, small state effects can shift token probabilities without altering the greedy answer, as seen in the biographies (Appendix~\ref{app:generation}).

\paragraph{Variation across architectures.}
The four checkpoints vary in two main respects. First, the final recurrent state retains a larger fraction of the exact-retrieval prefill shift in the MoE checkpoint ($R_S=0.29$) than in the dense checkpoints ($R_S=0.07$-0.12; Appendix Table~\ref{tab:retention-ci}). Second, Qwen checkpoints commit each entity name into KV entries at the name token itself in the two-fact binding test, whereas Nemotron-4B shifts that write by one token through its short causal convolution (Section~\ref{sec:readtime}). Nemotron-30B, a Mamba-2 MoE checkpoint, retains the least in the KV cache ($C_{\mathrm{KV}}=0.67$) and is the only checkpoint whose final-state swap flips answers (11\%). In its biographies, about a third of the attributes follow $B$ only when both modified memories are kept (Appendix~\ref{app:nemotron30b}).

\paragraph{Exceptions and boundary cases.}
Three appendix findings refine this general picture:
\begin{itemize}[leftmargin=1.4em,itemsep=1pt,topsep=2pt]
\item \textbf{Two-hop retrieval order.} When an entity mention precedes a related fact by up to 6k tokens, the later fact attends back during prefill and commits the two-hop link into its own KV entries. In reverse order, separated by thousands of tokens, the final state carries over a third of the effect in dense checkpoints ($R_S=0.34$-0.36 on 9B; 0.44-0.46 on 27B). On 9B, this share drops to 0.10 when 2k tokens follow the entity (Appendix~\ref{app:longctx}).
\item \textbf{MoE state share vs.\ list position.} The MoE recurrent-state share depends on position in long fact lists: It persists when the target fact appears first in the list but nearly disappears when it sits in the middle (Appendix~\ref{app:ctxlen}).
\item \textbf{One-digit arithmetic.} The first operand is committed at its own token and the following period, mainly at that next token in Qwen3.5-9B; a distributed partial sum is not ruled out (Appendix~\ref{app:arith-position}).
\end{itemize}

\paragraph{Limitations.}
We evaluate public checkpoints on controlled or lightly edited contexts: retrieval, instruction following, state tracking, one-digit arithmetic, single-template binding, paired SQuAD, two-hop retrieval mostly on 9B, word problems, dialogues, and biographies. We did not test open-ended generation on uncurated documents. Head localization resolves individual KV heads, not individual query heads sharing a KV head. Next-token writes pass through the short causal convolution in 9B arithmetic and Nemotron-4B binding, whereas 27B arithmetic relies on both convolution and matrix carries (Appendix~\ref{app:carry}). Qwen interventions replace whole residual blocks; hence, they include the FFN sublayer. Nemotron-4B shows the same split with its FFN layers not replaced. Moreover, causal interventions alone do not explain why the dense and MoE checkpoints differ in state share, because training recipe, active capacity, and FFN type vary together across them.

\paragraph{Implications for serving hybrid caches.}
Hybrid caches can be updated and quantized selectively by position and depth, because answers and bindings lie in KV entries at or immediately after their source tokens (Section~\ref{sec:apply}). A serving engine can checkpoint the recurrent state at prefix boundaries~\citep{pan2025marconi} and selectively recompute only the edited tokens plus the next token, analogous to selective chunk fusion in Transformers~\citep{yao2025cacheblend}. When overwriting only the edited tokens, keeping the stale state instead of a fresh one costs about 2 EM points in dense Qwen checkpoints and 8-10 points in 35B-A3B and Nemotron-4B (Appendix~\ref{app:apply}). Our two-hop control also shows that facts written after a mention of an edited entity may hold linked entries (Appendix~\ref{app:longctx}). For compression, KV precision should be preserved in the deepest attention layers first, whereas shallower layers tolerate aggressive quantization. Finally, separately keeping $\mathrm{KV}^\ast$ or $S^\ast$ isolates which memory caused an error when diagnosing a faulty reused cache. These remain offline accuracy tests rather than a full serving system: We did not measure wall-clock latency, memory overhead, or insertion/deletion edits. Nor do small query-time state-swap effects justify discarding recurrent layers or recurrent prefill, which help produce the very KV entries the query relies on.

%% file: sections/conclusion.tex
\section{Conclusion}
\label{sec:conclusion}

A \emph{compute-commit-retrieve} pathway reconciles weak query-time state swaps with active recurrent computation in hybrid language models:

\paragraph{Recurrent computation reaches the answer through the KV cache.}
Swapping the final recurrent state flips no exact-retrieval answer across four hybrid language models spanning GDN, Mamba-2, dense, and MoE architectures. However, replacing recurrent-block contributions during prefill flips every pair. Keeping only the recomputed KV cache ($\mathrm{KV}^\ast$) preserves 70-93\% of the margin shift. This KV-carried effect concentrates at the evidence token inside the value vectors of a few deep attention KV heads on exact retrieval. The same split holds across 8k-token contexts and complete generated outputs, from SQuAD passages to multi-step reasoning, dialogue facts, and biographies.

\paragraph{Bindings are resolved at read time and decodable state need not control the answer.}
Entity-label bindings under competing facts are marked in KV entries at or immediately after each entity name, rather than at the label tokens or in the final recurrent state. The query, therefore, resolves bindings when reading the cache. Linear probes can decode isolated labels from recurrent matrix states at 100\% accuracy even when those states do not control generation; however, they struggle under competing bindings.

\paragraph{Practical implications and a methodological lesson.}
Content and bindings land in predictable KV slots and deep layers. Overwriting only the KV entries at edited tokens and the next token, therefore, recovers 84-93\% of complete edited SQuAD answers across all four models while recomputing a median of four tokens instead of about 100. Likewise, INT2 quantization costs more accuracy in the deepest four attention layers than in all shallower layers combined in every Qwen checkpoint. More broadly, studying any single memory in a multi-memory architecture requires tracing what it writes into downstream caches during prefill, not only what it holds at query time.

%% file: sections/appendix_roadmap.tex
\begingroup
\definecolor{rmbg}{HTML}{F5F5F7}
\definecolor{rmink}{HTML}{1D1D1F}
\definecolor{rmmuted}{HTML}{6E6E73}
\par\vspace{2pt}\noindent
\begin{tikzpicture}
\node [fill=rmbg,rounded corners=6pt,inner sep=9pt,outer sep=0pt] {%
  \begin{minipage}{\dimexpr\linewidth-18pt\relax}
  \sffamily\footnotesize\raggedright\color{rmink}\linespread{1.22}\selectfont
  {\bfseries Appendix guide:} {\color{rmmuted}what each section covers}\par\vspace{5pt}
  \renewcommand{\arraystretch}{1.30}
  \setlength{\tabcolsep}{5pt}
  \begin{tabular}{@{} >{\bfseries}l >{\bfseries}l p{0.62\linewidth} >{\color{rmmuted}}r @{}}
  \ref{app:data} & Setup \& metrics & Prompts, filtering, checkpoints, compute checks, and formulas. & p.\,\pageref{app:data} \\
  \ref{app:controls} & Core controls & 9B diagnostics, 27B depth curves, 5-model table, and Nemotron-30B. & p.\,\pageref{app:controls} \\
  \ref{app:localization} & Localization \& carries & Position/head maps, full binding matrix, arithmetic, and conv vs.\ state. & p.\,\pageref{app:localization} \\
  \ref{app:longctx-binding} & Long contexts \& probes & 2k-8k scaling, two-hop routing, and probe collapse under binding load. & p.\,\pageref{app:longctx-binding} \\
  \ref{app:natural} & Natural text \& editing & SQuAD, multi-step generation, failure modes, suffix transfer, edits, INT2/3. & p.\,\pageref{app:natural} \\
  \end{tabular}
  \end{minipage}%
};
\end{tikzpicture}
\par\vspace{6pt}
\endgroup

%% file: sections/appendix_protocol.tex
\section{Experimental protocol}
\label{app:data}\label{app:repro}

This appendix specifies the prompt templates, pair-filtering rules, model checkpoints, compute environments, numerical checks, and metric definitions used throughout the article.

\subsection{Prompt templates and pair filtering}

Answers in the synthetic tasks are tokenizer-filtered single tokens. Each core task uses one fixed template with varied slot values (below; each query follows the context with a single leading space); sensitivity to wording is tested across five retrieval paraphrases in Appendix~\ref{app:crossarch}. Natural-text and suffix-transfer selection is detailed in Appendix~\ref{app:natural}.

\begingroup
\definecolor{cardink}{HTML}{1D1D1F}
\definecolor{cardmuted}{HTML}{6E6E73}
\definecolor{retbg}{HTML}{F5F5F7}\definecolor{retacc}{HTML}{1D1D1F}
\definecolor{insbg}{HTML}{F5F5F7}\definecolor{insacc}{HTML}{1D1D1F}
\definecolor{stbg}{HTML}{F5F5F7}\definecolor{stacc}{HTML}{1D1D1F}
\definecolor{arbg}{HTML}{F5F5F7}\definecolor{aracc}{HTML}{1D1D1F}
\definecolor{lcbg}{HTML}{F5F5F7}\definecolor{lcacc}{HTML}{1D1D1F}
\newcommand{\promptcard}[7]{%
  \begin{tikzpicture}[baseline=(card.north)]
  \node (card) [fill=#1,rounded corners=6pt,inner sep=7pt,outer sep=0pt] {%
    \begin{minipage}[t][#3][t]{\dimexpr0.488\linewidth-14pt\relax}
    \sffamily\footnotesize\raggedright\color{cardink}\linespread{1.14}\selectfont
    {\bfseries\color{#2} #4}\par\vspace{3pt}
    {\color{cardmuted}\textit{Context:}} #5\par\vspace{2pt}
    {\color{cardmuted}\textit{Query:}} #6\par\vspace{2pt}
    {\color{cardmuted}\textit{Pair:}} #7
    \end{minipage}%
  };
  \end{tikzpicture}%
}
\par\smallskip\noindent
\promptcard{retbg}{retacc}{60pt}{Exact retrieval}
  {The access label assigned to \{entity\} is \{label\}.}
  {The access label assigned to \{entity\} is}
  {$A,B$ assign different labels to the same entity.}\hfill
\promptcard{insbg}{insacc}{60pt}{Instruction following}
  {For the final question, output only the label \{label\}.}
  {What label should be returned? The label is}
  {$A,B$ instruct different target labels.}
\par\vspace{5pt}\noindent
\promptcard{stbg}{stacc}{70pt}{State tracking}
  {Slot one holds \{a\}. Slot two holds \{b\}. [The two slots are swapped.] (repeated)}
  {Slot one now holds}
  {$A,B$ swap the initial assignment (\{a\} $\leftrightarrow$ \{b\}).}\hfill
\promptcard{arbg}{aracc}{70pt}{Arithmetic}
  {The first number is \{X\}. The second number is \{Y\}.}
  {The sum of the two numbers is}
  {$A,B$ change only \{X\}; neither contains the sum.}
\par\vspace{5pt}\noindent
\begin{tikzpicture}
\node [fill=lcbg,rounded corners=6pt,inner sep=7pt,outer sep=0pt] {%
  \begin{minipage}{\dimexpr\linewidth-14pt\relax}
  \sffamily\footnotesize\raggedright\color{cardink}\linespread{1.14}\selectfont
  {\bfseries\color{lcacc} Long-context filler}\par\vspace{3pt}
  {\color{cardmuted}\textit{Filler unit:}} The access label for subject \{i\} is \{label\}. {\color{cardmuted}(padded around one exact-retrieval target fact).}
  \end{minipage}%
};
\end{tikzpicture}
\par\smallskip
\endgroup

\paragraph{Pair selection and uncertainty estimates.}
Each synthetic task generates 300 candidate pairs with identical queries and token-aligned contexts. A pair passes the clean filter only when, in both clean runs, the unnormalized logit of the correct answer exceeds that of the alternative by more than $\tau=3$. Across core tasks, filter pass rates are 97-100\%: Qwen3.5-9B passes 300/300 on exact retrieval, instruction following, and state tracking; 9B-Base passes 299/300, 300/300, and 300/300; and Qwen3.5-2B passes 300/300, 300/300, and 291/300. A computed-answer parity task passes 0/300 in both base and post-trained models and is excluded. Arithmetic uses 300 retrieval, 120 prefill/selective-reset, and 104 (9B) or 106 (27B) position-control pairs.

Bracketed ranges in the synthetic result tables (Appendices~\ref{app:controls}-\ref{app:longctx}) report 95\% pair-level bootstrap confidence intervals (CIs). These intervals capture within-template variability rather than cross-template variance. Pointwise intervals for the cumulative-depth sweeps are presented in Appendix~\ref{app:crossarch}. Natural-language proportions in Appendix~\ref{app:multitoken} report 95\% Wilson intervals.

\subsection{Models, compute environments, and numerical checks}

All language-model checkpoints are evaluated without fine-tuning in released BF16 weights (recurrent tensors retain native dtypes); only diagnostic linear and multilayer perceptron (MLP) readouts are trained. Unlike Qwen blocks, Nemotron separates recurrent/attention layers from FFN layers, which remain unpatched during block substitutions. Table~\ref{tab:protocol-models} summarizes the checkpoints and exact-retrieval sample sizes, Table~\ref{tab:protocol-env} maps runs to hardware and software stacks, and Table~\ref{tab:protocol-checks} summarizes implementation verification checks.

\begin{table}[!htbp]
\caption{Hybrid checkpoints evaluated in this study. Layer counts list total layers (recurrent/attention); in Nemotron, standalone FFN/MoE layers are interleaved with Mamba-2 and attention layers (42 total in 4B; 52 total including 23 MoE layers in 30B). Exact-retrieval sample sizes ($n_{\mathrm{ret}}/n_{\mathrm{pre}}$) match the unified five-checkpoint summary in Appendix~\ref{app:crossarch}; prefill counts also apply to post-prefill selective resets.}
\label{tab:protocol-models}
\centering\footnotesize
\setlength{\tabcolsep}{4pt}
\begin{tabular}{@{}l>{\raggedright\arraybackslash}p{0.35\linewidth}ccc@{}}
\toprule
Model & Public checkpoint ID & Layers (Rec./Attn.) & FFN/Routing & $n_{\mathrm{ret}}/n_{\mathrm{pre}}$ \\
\midrule
\multicolumn{5}{@{}l}{\emph{Primary evaluation suite (four checkpoints)}} \\
Qwen3.5-9B & \texttt{\scriptsize Qwen/Qwen3.5-9B} & 32 (24 GDN/8) & Dense & 300/120 \\
Qwen3.6-27B & \texttt{\scriptsize Qwen/Qwen3.6-27B} & 64 (48 GDN/16) & Dense & 150/100 \\
Nemotron-4B & \texttt{\scriptsize nvidia/NVIDIA-Nemotron-3-Nano-4B-BF16} & 42 (21 Mamba-2/4) & Dense (separate) & 60/60 \\
Qwen3.6-35B-A3B & \texttt{\scriptsize Qwen/Qwen3.6-35B-A3B} & 40 (30 GDN/10) & MoE (top-8/256) & 150/100 \\
\midrule
\multicolumn{5}{@{}l}{\emph{Fifth checkpoint (Appendix~\ref{app:nemotron30b})}} \\
Nemotron-30B & \texttt{\scriptsize nvidia/NVIDIA-Nemotron-3-Nano-30B-A3B-BF16} & 52 (23 Mamba-2/6) & MoE (23 separate) & 148/80 \\
\midrule
\multicolumn{5}{@{}l}{\emph{Auxiliary controls and scale pilots}} \\
Qwen3.5-9B-Base & \texttt{\scriptsize Qwen/Qwen3.5-9B-Base} & 32 (24 GDN/8) & Dense (pretrained) & 299/100 \\
Qwen3.5-2B & \texttt{\scriptsize Qwen/Qwen3.5-2B} & \multicolumn{2}{c}{Dense GDN hybrid (query-time control)} & 300/--- \\
Qwen3.5-0.8B & \texttt{\scriptsize Qwen/Qwen3.5-0.8B} & \multicolumn{2}{c}{Dense GDN hybrid (pilot \& export check)} & Pilot \\
\bottomrule
\end{tabular}
\end{table}

\begin{table}[!htbp]
\caption{Hardware and software environments across experiments. All runs use released BF16 weights.}
\label{tab:protocol-env}
\centering\footnotesize
\setlength{\tabcolsep}{4.5pt}
\begin{tabular}{@{} >{\raggedright\arraybackslash}p{0.18\linewidth} >{\raggedright\arraybackslash}p{0.44\linewidth} >{\raggedright\arraybackslash}p{0.32\linewidth} @{}}
\toprule
Hardware (1 GPU) & Experiments & Software stack \\
\midrule
H200 &
Core query-time swaps, depth sweeps, matched controls, original selective-reset runs, and probe analyses (default unless listed below). &
Qwen: PyTorch 2.11.0+cu128, Transformers 5.17.0, scaled dot-product attention, \texttt{flash-linear-attention} 0.5.2 (native PyTorch convolution). \\
\addlinespace[4pt]
A100 80GB &
Retention-ratio reruns (App.~\ref{app:crossarch}); 35B-A3B \& Nemotron SQuAD runs (App.~\ref{app:multitoken}); position/head KV localization (Apps.~\ref{app:position}, \ref{app:heads}); generated answers (App.~\ref{app:generation}); long-context \& two-hop tests (App.~\ref{app:longctx}); swapped binding (App.~\ref{app:binding}); arithmetic position controls \& beyond-9B selective resets (Apps.~\ref{app:arith-position}, \ref{app:controls}); carry split (App.~\ref{app:carry}); cache editing \& quantization (App.~\ref{app:apply}). &
Qwen: same as above.\newline
Nemotron: PyTorch 2.6.0+cu124, Transformers 4.53.3, \texttt{mamba-ssm} 2.2.6.post3, \texttt{causal-conv1d} 1.7.0 (matching released Nemotron modeling code). \\
\addlinespace[4pt]
RTX PRO 6000 Blackwell (96 GB) &
Qwen3.5-9B and Qwen3.6-27B SQuAD complete-answer runs and suffix-transfer runs (Apps.~\ref{app:multitoken}, \ref{app:state-suffix}). &
Qwen stack (same as above). \\
\bottomrule
\end{tabular}
\end{table}

\paragraph{Cross-GPU reproducibility and routing speedup.}
Rerunning the Nemotron exact-retrieval selective-reset test in the A100 environment reproduces $C_{\mathrm{KV}}=0.87$ (Nemotron-4B) and $0.67$ (Nemotron-30B). Because BF16 numerics differ slightly across GPUs, the clean-correct subsets of the same SQuAD pool differ by a few pairs between the Blackwell complete-answer runs and the A100 editing/quantization runs (168/170 versus 167/172 pairs for 9B/27B). For generation on Nemotron-30B, we replace the released routed-expert loop, which visits all 128 experts in every MoE layer, with a loop over only the selected experts in the same order; logits and generated tokens are bitwise identical while decoding is $5.5\times$ faster.

\begin{table}[!htbp]
\caption{Implementation and numerical verification checks.}
\label{tab:protocol-checks}
\centering\footnotesize
\setlength{\tabcolsep}{4.5pt}
\begin{tabular}{@{} >{\raggedright\arraybackslash}p{0.23\linewidth} >{\raggedright\arraybackslash}p{0.24\linewidth} >{\raggedright\arraybackslash}p{0.47\linewidth} @{}}
\toprule
Check & Scope & Observed result/protocol detail \\
\midrule
Cache export/reinsertion & Qwen3.5-9B, 0.8B & Preserves greedy continuation; worst-case answer-position Kullback-Leibler (KL) divergence $1.6\times10^{-3}$ nats. \\
\addlinespace[2pt]
Teacher-forced scoring & SQuAD (first pair, base answer vs.\ uninterrupted forward) & Sequence discrepancy $<0.005$ nats; tokenwise top-1 choices agree; input cache preserved. \\
\addlinespace[2pt]
Contribution no-op & 9B \& 27B ($n=120$ per task; exact retrieval, state tracking) & Max answer-margin discrepancy $0.125$ logits (9B retrieval; 27B both tasks) and $0.1875$ logits (9B state tracking). \\
\addlinespace[2pt]
Corruption \& boundary checks & Noise controls; suffix transfer & Original corruption controls average three fixed seeds; boundary/suffix checks are reported in Appendix~\ref{app:state-suffix}. \\
\addlinespace[2pt]
Baselines \& logging & All runs & Excluded an earlier position control using an empty-position mask (halving effects). Depth sweeps use an empty-layer baseline; position-restricted prefill (Sec.~\ref{sec:readtime}) maintains each layer's own output at unpatched positions and compares with a direct clean forward. Selective reset and source specificity use separate code paths. Logs save configs, inputs, per-pair outputs, and aggregates. \\
\bottomrule
\end{tabular}
\end{table}

\subsection{Factorial effects, interaction identity, and normalized ratios}
\label{app:metrics}

For the query-time $2\times 2$ cross $(\mathrm{KV}_i,S_j)$ with margins $m_{ij}=\mathrm{logit}(y_A\mid\mathrm{KV}_i,S_j)-\mathrm{logit}(y_B\mid\mathrm{KV}_i,S_j)$ ($i,j\in\{A,B\}$), we compute each memory's average effect across settings of the other memory, their interaction, and relative KV dominance:
\begin{gather*}
\Ekv=\tfrac12[(m_{AA}-m_{BA})+(m_{AB}-m_{BB})],\qquad
\Es=\tfrac12[(m_{AA}-m_{AB})+(m_{BA}-m_{BB})],\\
I=m_{AA}-m_{AB}-m_{BA}+m_{BB},\qquad
O=\frac{|\Ekv|-|\Es|}{|\Ekv|+|\Es|}.
\end{gather*}
The contrasts cancel fixed answer-token offsets, $I$ measures memory interaction at query time, and $O>0$ indicates a larger KV-cache effect.

For post-prefill selective resets, let $D=\mathbb{E}[m_A-m(\mathrm{KV}^{\ast},S^{\ast})]$ denote the mean prefill shift and $J=\mathbb{E}[m_A-m(\mathrm{KV}^{\ast},S_A)-m(\mathrm{KV}_A,S^{\ast})+m(\mathrm{KV}^{\ast},S^{\ast})]$ the mean post-prefill interaction; the numerators of $C_{\mathrm{KV}}$ and $R_S$ sum to $D+J$, yielding $C_{\mathrm{KV}}+R_S=1+J/D$. Table~\ref{tab:protocol-ratios} summarizes the normalized ratio metrics used across localization and control experiments.

\begin{table}[!htbp]
\caption{Summary of normalized ratio metrics used for a restricted intervention with answer margin $m_P$ (or layer-$\ell$ depth sweep margin $m_\ell$).}
\label{tab:protocol-ratios}
\centering\footnotesize
\setlength{\tabcolsep}{4.5pt}
\begin{tabular}{@{}lll@{}}
\toprule
Metric name & Definition & Used in \\
\midrule
KV retention ratio & $C_{\mathrm{KV}} = \mathbb{E}[m_A - m(\mathrm{KV}^\ast,S_A)]/D$ & Fig.~\ref{fig:generality}a; Appendices~\ref{app:crossarch}, \ref{app:longctx} \\
State retention ratio & $R_S = \mathbb{E}[m_A - m(\mathrm{KV}_A,S^\ast)]/D$ & Appendices~\ref{app:crossarch}, \ref{app:longctx}, \ref{app:multitoken}, \ref{app:generation} \\
Share of prefill shift & $\mathbb{E}[m_A - m_P]/D$ & Appendices~\ref{app:position}, \ref{app:longctx} \\
Mean per-pair recovery & $\mathbb{E}\big[(m_A - m_\ell)/(m_A - m^\ast)\big]$ & Fig.~\ref{fig:localization}a; Appendix~\ref{app:crossarch} \\
Share of $\mathrm{KV}^\ast$-only effect & $\mathbb{E}[m_A - m_P]/\mathbb{E}[m_A - m(\mathrm{KV}^\ast,S_A)]$ & Fig.~\ref{fig:localization}b-c; Appendices~\ref{app:heads}, \ref{app:longctx} \\
Fraction of the clean gap & $\mathbb{E}[m_A - m_P]/\mathbb{E}[m_A - m_B]$ & Fig.~\ref{fig:binding}; Appendices~\ref{app:binding}, \ref{app:arith-position}, \ref{app:carry} \\
\bottomrule
\end{tabular}
\end{table}

\paragraph{Data and ethics.}
The study uses public model checkpoints, synthetic contexts, and public SQuAD passages. It conducts no human-subject experiments and accesses no private user data. The white-box interventions introduce no external cache-corruption interface.

%% file: sections/appendix_controls.tex
\section{Core pathway controls and cross-architecture replication}
\label{app:controls}\label{app:fullprimary}\label{app:crossarch}

This appendix documents the primary Qwen3.5-9B diagnostic numbers, content-specificity and depth-matched prefill controls, Qwen3.6-27B cumulative depth sweeps, unified five-checkpoint exact-retrieval retention ratios, and the fifth checkpoint (Nemotron-30B).

\subsection{Primary diagnostics and intervention controls on Qwen3.5-9B}

\textbf{Takeaway.} \emph{Across all core tasks on Qwen3.5-9B, the KV cache outweighs the recurrent state in every single pair, recurrent prefill redirects answers to any chosen source $B$ or $C$, and keeping $\mathrm{KV}^\ast$ alone preserves 100\% of induced reversals (Table~\ref{tab:main}).}

\begin{table}[!htbp]
\caption{Primary three-test diagnostics on Qwen3.5-9B (supporting Fig.~\ref{fig:three-tests}). Top: query-time cache swaps ($n=300$/task; 95\% bootstrap half-widths $\le 0.3$ logits for $\Ekv$, $\le 0.1$ for $\Es$). Bottom: post-prefill selective resets ($n=120$/task; \% preferring $y_B$ over $y_A$, with mean margins $m$ in parentheses, positive favors $A$).}
\label{tab:main}\label{tab:mediation}
\centering\small
\setlength{\tabcolsep}{4.5pt}
\begin{tabular}{lccccc}
\toprule
\multicolumn{6}{@{}l}{\emph{Query-time cache swaps ($n=300$ per task)}} \\
Task & $\Ekv$ (logits) & $\Es$ (logits) & $O$ & KV/State flip & $|I|$ (signed $I$) \\
\midrule
Exact retrieval & 18.5 & 1.4 & 0.85 & 100\%/0\% & 0.95 (+0.08) \\
Instruction following & 24.0 & 2.9 & 0.78 & 100\%/0\% & 1.07 (\textminus{}0.02) \\
State tracking & 13.5 & \textminus{}0.6 & 0.92 & 100\%/0\% & 0.90 (+0.04) \\
Arithmetic & 10.8 & 0.4 & 0.93 & 100\%/0\% & --- \\
\midrule
\multicolumn{6}{@{}l}{\emph{Post-prefill selective resets after recurrent prefill ($n=120$ per task; \% following $B$/mean margin)}} \\
Operation & \multicolumn{2}{c}{Exact retrieval} & \multicolumn{2}{c}{State tracking} & Arithmetic \\
\midrule
Clean baseline $\to$ Prefill & \multicolumn{2}{c}{0\% (+9.9) $\to$ 100\% (\textminus{}10.0)} & \multicolumn{2}{c}{0\% (+6.2) $\to$ 100\% (\textminus{}6.4)} & 0\% $\to$ 100\% \\
\rowcolor{rowhi}\textbf{$\mathrm{KV}^\ast$-only (reset $S$)} & \multicolumn{2}{c}{\textbf{100\%} (\textminus{}8.6)} & \multicolumn{2}{c}{\textbf{100\%} (\textminus{}7.0)} & \textbf{100\%} \\
$S^\ast$-only (reset $\mathrm{KV}$) & \multicolumn{2}{c}{0\% (+8.5)} & \multicolumn{2}{c}{0\% (+6.7)} & 0\% \\
Reset/install macro-block-7 KV & \multicolumn{2}{c}{57\% (\textminus{}0.3)/47\% (+0.3)} & \multicolumn{2}{c}{98\% (\textminus{}2.6)/3\% (+2.4)} & --- \\
\bottomrule
\end{tabular}
\end{table}

\begin{figure}[!htbp]
\centering
\includegraphics[width=\textwidth]{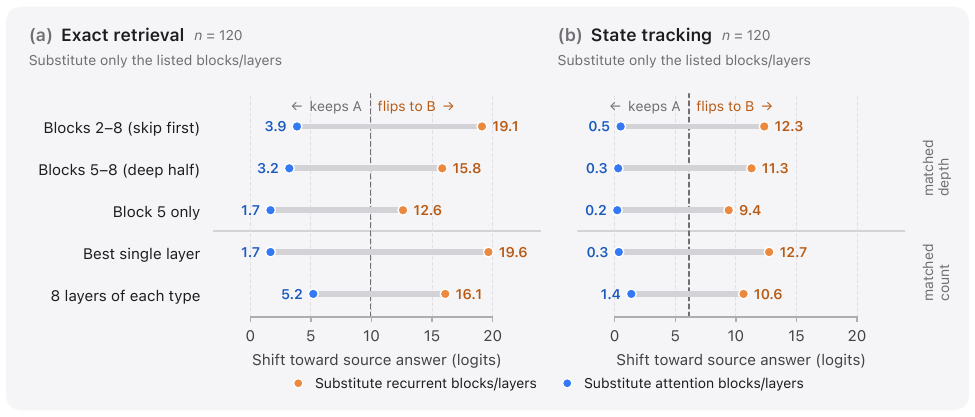}
\caption{Depth- and count-matched prefill controls on Qwen3.5-9B ($n=120$ per task). \textbf{(a)}~Exact retrieval. \textbf{(b)}~State tracking. Leaving macro-block~1 clean preserves 100\% of recurrent-prefill reversals ($19.11$ and $12.34$ logits vs.\ 0\% for attention); blocks 5-8 retain 99\% on retrieval ($15.8$ logits). Strongest single layers are Recurrent Layer~1 vs.\ Attention Layer~20/24; 8-layer recurrent averages five random 8-of-24 subsets against all eight attention layers.}
\label{fig:matched-controls}
\end{figure}

\begin{itemize}[leftmargin=1.4em,itemsep=2pt,topsep=2pt]
\item \textbf{Per-pair dominance \& exact margins.} The KV effect exceeds the state effect in every pair (minimum gaps $8.3/13.9/8.7$ logits). Exact-retrieval cell means $(m_{AA},m_{AB},m_{BA},m_{BB})=(9.9,8.4,-8.6,-10.0)$ track the KV cache under either state. Macro-block~7 holds the strongest single attention layer ($9.58$ logits vs.\ $2.59$ in macro-block~8). However, resetting or installing it alone never suffices (Table~\ref{tab:main}).
\item \textbf{Source specificity \& state interpolation.} On exact retrieval ($n=120$), substituting source $B$ makes $y_B$ top-1 in 91/120 (76\%, margin $+9.98$), a third source $C$ makes $y_C$ top-1 in 106/120 (88\%, $y_C$-over-$y_A=+9.67$, $y_B$-over-$y_A=-0.04$), and equal-norm noise never makes $y_B$ top-1 ($-0.07$). Linearly interpolating $S_\alpha=(1-\alpha)S_A+\alpha S_B$ ($\alpha\in\{0,.25,.5,.75,1\}$) shifts margins smoothly with 0\% flips and minimal unrelated-suffix KL ($0.053/0.052$ nats vs.\ $7.63/6.35$ for equal-norm noise).
\item \textbf{Depth- and count-matched controls.} Leaving macro-block~1 clean preserves 100\% of recurrent-prefill reversals (0\% for attention). Substituting only macro-blocks 5-8 still reverses 99\% of retrieval pairs; matching the number of patched recurrent and attention layers leaves the same asymmetry (Fig.~\ref{fig:matched-controls}).
\item \textbf{Sublayers, spatial spread, and scale/pretraining controls.} Both recurrent sublayers transfer the shift ($n=90$: mixer/FFN $19.2/19.8$ logits on retrieval, $12.5/12.5$ on state tracking, vs.\ attention-block $0.5/4.2$ and $-1.0/1.5$). At query time, swapping the deepest two (or four) of eight attention layers flips 81/30\% (or 100/100\%) of pairs; random token replacement at 10/25/50/75\% flips 12/22/49/79\% (retrieval) and 16/28/54/78\% (state tracking). Pretrained Qwen3.5-9B-Base reproduces 100/0\% query-time flips ($O=0.82/0.76/0.93$) and 99/1\% $\mathrm{KV}^\ast$-only/$S^\ast$-only retrieval flips; Qwen3.5-2B results in 100/0\% query-time flips on all three tasks, and arithmetic selective resets replicate at 97.5-100\% $\mathrm{KV}^\ast$-only vs.\ 0-2.5\% $S^\ast$-only across 27B, 35B-A3B, Nemotron-4B, and Nemotron-30B.
\end{itemize}

\subsection{Cumulative-depth sweeps and cross-architecture replication}
\label{app:figure-intervals}

\begin{figure}[!htbp]
\centering
\includegraphics[width=\textwidth]{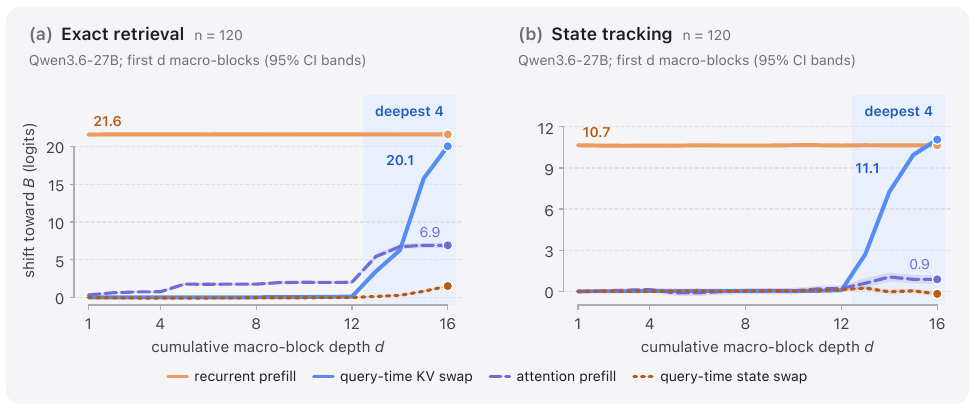}
\caption{Cumulative prefill and query-time swaps on Qwen3.6-27B across all 16 macro-block depths ($n=120$ per task; shaded bands show pointwise 95\% pair-level bootstrap intervals over 10,000 draws, seed 0). \textbf{(a)}~Exact retrieval: Recurrent prefill stays at $21.6$ logits from $d=1$, whereas query-time KV stays $\le 0.11$ through $d=12$ before rising through $3.45/6.25/15.81/20.05$ over $d=13$-16. \textbf{(b)}~State tracking: Recurrent prefill stays at $10.6$-$10.7$ logits, whereas query-time KV rises from $0.07$ ($d=12$) to $2.71/7.25/9.95/11.07$ over $d=13$-16.}
\label{fig:depth-curves}
\end{figure}

\textbf{Takeaway.} \emph{Cumulative depth sweeps on Qwen3.6-27B reveal a sharp role reversal across depth: Recurrent prefill saturates by macro-block~1, whereas query-time KV control emerges almost exclusively in the deepest four macro-blocks ($d=13$-$16$; Fig.~\ref{fig:depth-curves}). Across five checkpoints, dense hybrids retain $C_{\mathrm{KV}}=0.87$-$0.93$ versus $0.67$-$0.70$ in MoE hybrids (Table~\ref{tab:lifecycle-arch-main}).}

In Fig.~\ref{fig:depth}a of the main text, installing $\mathrm{KV}^\ast$ only in the first $\ell$ attention layers with clean state $S_A$ (mean per-pair recovery $[m_A-m_\ell]/[m_A-m^\ast]$) stays $\le 0.01$ across the first 12 of 16 attention layers on Qwen3.6-27B before rising to $.16/.29/.73/.93$ over the final four layers ($n=100$ for Qwen, $60$ for Nemotron-4B, $100$ for Nemotron-30B; Table~\ref{tab:kv-depth-intervals} presents every depth with pointwise intervals). Table~\ref{tab:lifecycle-arch-main} unifies the five-checkpoint exact-retrieval pathway and retention-ratio decomposition ($C_{\mathrm{KV}}+R_S=1+J/D$).

\input{tables/kv_depth_intervals.tex}

\begin{table}[!htbp]
\caption{Unified exact-retrieval pathway and retention ratios across all evaluated checkpoints ($n_{\mathrm{ret}}/n_{\mathrm{pre}}$ listed in Table~\ref{tab:protocol-models}). Retrieve and Prefill report preference-flip rates; $\mathrm{KV}^\ast$-only and $S^\ast$-only report source preference after post-prefill selective reset; brackets present 95\% pair-level bootstrap intervals (2,000 resamples, seed 19). $^\dagger$Retention CIs for 27B and 35B-A3B come from a deterministic rerun on the exact same pairs (means match within $0.04$ logits; $C_{\mathrm{KV}}$ agrees to two decimals; 35B-A3B $\mathrm{KV}^\ast$-only is 98\% vs.\ 96\% originally).}
\label{tab:lifecycle-arch-main}\label{tab:retention-ci}
\centering\footnotesize
\setlength{\tabcolsep}{2.8pt}
\begin{tabular}{@{}llcccccc@{}}
\toprule
Model & Arch. & Retrieve & Prefill & $\mathrm{KV}^\ast$/$S^\ast$ & $C_{\mathrm{KV}}$ & $R_S$ & $J/D$ \\
 & & KV/state & rec/attn & reset & & & \\
\midrule
Qwen3.5-9B & GDN, dense & 100/0\% & 100/10\% & 100/0\% & 0.929\,[.922,.936] & 0.072\,[.065,.080] & 0.002\,[\textminus{}.009,.014] \\
Qwen3.6-27B$^\dagger$ & GDN, dense & 100/0\% & 100/1\% & 100/0\% & 0.928\,[.923,.933] & 0.071\,[.066,.077] & \textminus{}0.001\,[\textminus{}.009,.007] \\
Nemotron-4B & Mamba-2, dense & 100/0\% & 100/0\% & 100/0\% & 0.871\,[.860,.884] & 0.123\,[.110,.136] & \textminus{}0.006\,[\textminus{}.022,.012] \\
\midrule
Qwen3.6-35B-A3B$^\dagger$ & GDN, MoE & 99/0\% & 100/0\% & 96/0\% & 0.699\,[.686,.713] & 0.294\,[.281,.307] & \textminus{}0.007\,[\textminus{}.022,.009] \\
Nemotron-30B & Mamba-2, MoE & 90/11\% & 100/0\% & 73/5\% & 0.666\,[.646,.687] & 0.247\,[.226,.269] & \textminus{}0.087\,[\textminus{}.116,\textminus{}.056] \\
\midrule
Qwen3.5-9B-Base & GDN, pretrain & 100/0\% & 100/--- & 99/1\% & 0.914\,[.904,.923] & 0.087\,[.078,.098] & 0.002\,[\textminus{}.013,.016] \\
\bottomrule
\end{tabular}
\end{table}

\begin{itemize}[leftmargin=1.4em,itemsep=2pt,topsep=2pt]
\item \textbf{Dense vs.\ MoE separation.} Query-time $(\Ekv,\Es,O)$ across the five checkpoints (row order of Table~\ref{tab:lifecycle-arch-main}) are $(18.5,1.4,.85)$, $(20.0,1.5,.86)$, $(19.2,2.8,.74)$, $(15.5,6.8,.39)$, and $(11.5,4.7,.41)$. Dense checkpoints cleanly separate from MoE ($C_{\mathrm{KV}}\ge 0.86$ vs.\ $\le 0.71$), though the attention-layer ratio alone does not explain the ordering (Nemotron-30B has 11.5\% attention layers vs.\ 9.5\% in Nemotron-4B), and the training recipe remains confounded with the FFN type.
\item \textbf{Routing \& paraphrase invariance.} Varying 35B-A3B router top-$k\in\{8,32,256\}$ leaves $O=.40/.37/.41$ and $C_{\mathrm{KV}}=.69/.68/.70$ nearly unchanged ($n\le 50$, 100\% clean pass; top-1 passes only 12\%). Across five retrieval paraphrases ($n=60$ each), 27B maintains 100/0\% flips ($O=.82$-$.89$) and 35B-A3B maintains 93-100/0-5\% flips ($O=.34$-$.52$).
\end{itemize}

\subsection{Fifth checkpoint: Nemotron-30B}
\label{app:nemotron30b}

Nemotron-3-Nano-30B-A3B (Mamba-2 + MoE) follows the same \emph{compute-commit-retrieve} pathway ($S^\ast$-only shifts at most 5\% of answers to $B$ in every test), but retains less of the prefill effect in the KV cache alone and exhibits the only clearly negative memory interaction ($J/D=-0.087$):
\begin{itemize}[leftmargin=1.4em,itemsep=2pt,topsep=2pt]
\item \textbf{Exact retrieval \& localization.} Query-time KV/state swaps flip 90/11\%; $\mathrm{KV}^\ast$-only maintains 73\% following $B$ ($C_{\mathrm{KV}}=0.67$, $R_S=0.25$). Depth recovery rises only in the final two of six attention layers ($.25$, then $.66$; Table~\ref{tab:kv-depth-intervals}); the evidence token alone carries 87\% of $\mathrm{KV}^\ast$-only (Appendix~\ref{app:position}), and swapped bindings sit at ``is'' ($0.93$, Appendix~\ref{app:binding}).
\item \textbf{Broader regimes \& interaction.} $\mathrm{KV}^\ast$-only maintains 100\% of arithmetic pairs, 96\% of 8k-token pairs ($C_{\mathrm{KV}}$ rises as $0.81\to 0.87$ across 2k-8k; Appendix~\ref{app:longctx}), and 100\% of reasoning chains ($C_{\mathrm{KV}}=0.989$). Complete-answer transfer is lower on SQuAD ($61.4\%$ vs.\ $69.6\%$ prefill), dialogue ($76.4\%$ vs.\ $83\%$, with 18\% returning to an outdated value), and biographies ($63.9\%$ vs.\ $97.5\%$, with $33.1\%$ from $A$ and only $0.2\%$ under $S^\ast$-only, thus showing that roughly one third of biography attributes rely on both modified memories together; Appendix~\ref{app:natural}).
\item \textbf{Local editing.} Overwriting edited tokens plus the next token produces 84.8\% edited SQuAD answers (0\% random); refreshing the recurrent state lifts edited-token EM from 79.1\% to 91.8\% (Appendix~\ref{app:apply}).
\end{itemize}

%% file: tables/kv_depth_intervals.tex
\begin{table}[!htbp]
\caption{Pointwise intervals for the $\mathrm{KV}^\ast$-only depth sweep in exact retrieval (Fig.~\ref{fig:localization}a and Appendix~\ref{app:nemotron30b}). Each cell is the mean per-pair recovery $(m_A-m_\ell)/(m_A-m^\ast)$ when $\mathrm{KV}^\ast$ is kept only in the first $\ell$ attention layers (counted from the shallowest), with clean state $S_A$, followed by a 95\% pair-level bootstrap interval (10,000 resamples, seed 0). Column headers present each checkpoint's number of attention layers; $n=100$ pairs per checkpoint except Nemotron-4B ($n=60$). Dashes mark depths beyond a checkpoint's attention layers.}
\label{tab:kv-depth-intervals}
\centering\footnotesize
\setlength{\tabcolsep}{4pt}
\begin{tabular}{@{}rcccc@{}}
\toprule
$\ell$ & Qwen3.6-27B (16) & Qwen3.6-35B-A3B (10) & Nemotron-4B (4) & Nemotron-30B (6) \\
\midrule
1 & 0.001\,[0.000,0.002] & \textminus{}0.003\,[\textminus{}0.006,0.000] & 0.000\,[\textminus{}0.002,0.002] & \textminus{}0.002\,[\textminus{}0.008,0.003] \\
2 & 0.001\,[0.000,0.002] & \textminus{}0.004\,[\textminus{}0.008,0.000] & 0.004\,[0.000,0.008] & 0.000\,[\textminus{}0.005,0.006] \\
3 & 0.001\,[0.000,0.002] & \textminus{}0.004\,[\textminus{}0.008,0.000] & 0.046\,[0.037,0.055] & 0.002\,[\textminus{}0.006,0.010] \\
4 & 0.001\,[0.000,0.002] & \textminus{}0.003\,[\textminus{}0.007,0.000] & 0.869\,[0.857,0.881] & 0.007\,[\textminus{}0.001,0.015] \\
5 & 0.001\,[0.000,0.003] & \textminus{}0.003\,[\textminus{}0.008,0.001] & --- & 0.248\,[0.232,0.263] \\
6 & 0.001\,[0.000,0.003] & \textminus{}0.004\,[\textminus{}0.008,0.000] & --- & 0.657\,[0.638,0.677] \\
7 & 0.001\,[\textminus{}0.001,0.002] & \textminus{}0.001\,[\textminus{}0.006,0.003] & --- & --- \\
8 & 0.001\,[\textminus{}0.001,0.003] & 0.010\,[0.005,0.015] & --- & --- \\
9 & 0.002\,[0.000,0.004] & 0.495\,[0.479,0.511] & --- & --- \\
10 & 0.003\,[0.001,0.005] & 0.698\,[0.685,0.712] & --- & --- \\
11 & 0.004\,[0.002,0.006] & --- & --- & --- \\
12 & 0.005\,[0.003,0.007] & --- & --- & --- \\
13 & 0.159\,[0.149,0.170] & --- & --- & --- \\
14 & 0.288\,[0.277,0.300] & --- & --- & --- \\
15 & 0.733\,[0.720,0.746] & --- & --- & --- \\
16 & 0.928\,[0.922,0.933] & --- & --- & --- \\
\bottomrule
\end{tabular}
\end{table}

%% file: sections/appendix_localization.tex
\section{Fine-grained localization, binding, and carry mechanics}
\label{app:localization}

This appendix resolves the KV-carried prefill shift down to individual token positions, attention heads, entity-label bindings, arithmetic operands, and the split between short-convolution and matrix-state carries.

\subsection{Position-level KV localization}
\label{app:position}

\textbf{Takeaway.} \emph{Across all five checkpoints, installing $\mathrm{KV}^\ast$ solely at the evidence token $e$ with clean state $S_A$ recovers 79-87\% of the full $\mathrm{KV}^\ast$-only effect, whereas distractor facts carry at most 6\% and the final token carries nothing.}

\begin{table}[!htbp]
\caption{Recovery of the recurrent-prefill effect when $\mathrm{KV}^\ast$ is installed only at the listed positions in all attention layers, with clean recurrent state $S_A$ ($k=3$ distractor facts after the target fact, $n=100$ pairs per model). All 95\% pair-level bootstrap half-widths are at most $0.03$.}
\label{tab:position}
\centering\footnotesize
\setlength{\tabcolsep}{4pt}
\begin{tabular}{@{}lccccc@{}}
\toprule
Positions with $\mathrm{KV}^\ast$ & Qwen3.5-9B & Qwen3.6-27B & Qwen3.6-35B-A3B & Nemotron-4B & Nemotron-30B \\
\midrule
\rowcolor{rowhi}\textbf{Evidence token $e$} & \textbf{0.79} & \textbf{0.75} & \textbf{0.56} & \textbf{0.69} & \textbf{0.64} \\
Following period $e{+}1$ & 0.06 & 0.12 & 0.08 & 0.14 & 0.06 \\
Distractor facts & 0.06 & 0.03 & 0.01 & 0.00 & 0.00 \\
Final token/random distractor & 0.00 & 0.00 & 0.00 & 0.00 & 0.00 \\
All positions after $e$ & 0.12 & 0.15 & 0.08 & 0.14 & 0.06 \\
All positions from $e$ & 0.92 & 0.89 & 0.65 & 0.88 & 0.73 \\
\midrule
Full $\mathrm{KV}^\ast$-only (reset $S$) & 0.92 & 0.89 & 0.66 & 0.88 & 0.73 \\
\bottomrule
\end{tabular}
\end{table}

\begin{itemize}[leftmargin=1.4em,itemsep=2pt,topsep=2pt]
\item \textbf{Protocol.} Each exact-retrieval pair places the target fact first followed by $k\in\{0,3\}$ same-template distractor facts (seed 0, 300 candidates, $\tau=3$, first 100 passing pairs). Because $A$ and $B$ share every token before $e$, $\mathrm{KV}^\ast$ can differ from $\mathrm{KV}_A$ only at positions $\ge e$. Recovery is $(\mathbb{E}[m_A]-\mathbb{E}[m_P])/(\mathbb{E}[m_A]-\mathbb{E}[m^\ast])$.
\item \textbf{Depth \& distractor invariance.} Restricting installation to the deepest four attention layers changes every entry in Table~\ref{tab:position} by at most $0.011$ (Nemotron-4B has four attention layers in total). With $k=0$, the evidence token recovers $0.81/0.77/0.60/0.69/0.55$ and the following period $0.11/0.14/0.07/0.13/0.06$ across the five models.
\item \textbf{Sanity check.} Installing $\mathrm{KV}^\ast$ at all positions from $e$ matches full $\mathrm{KV}^\ast$-only within $0.002$ mean recovery (max per-pair BF16 margin difference $0.125$ logits dense, $0.875$ logits MoE).
\end{itemize}

\subsection{Head-level KV localization}
\label{app:heads}

\textbf{Takeaway.} \emph{At the evidence token in the deepest four attention layers, the entire effect travels through value vectors (keys alone recover $\le 0.02$), concentrated in a few KV heads (Table~\ref{tab:heads}).}

\begin{table}[!htbp]
\caption{Head-level KV localization at the evidence token ($k=3$ distractor facts, $n=100$ pairs per model). Upper rows are shares of the $\mathrm{KV}^\ast$-only effect (all-head 95\% bootstrap half-widths $\le 0.03$). Lower rows are shares of the all-head effect for KV heads ranked on one half of pairs and evaluated on the held-out half ($n=50$).}
\label{tab:heads}
\centering\small
\setlength{\tabcolsep}{5pt}
\begin{tabular}{lcccc}
\toprule
Condition (deepest four attention layers) & Qwen3.5-9B & Qwen3.6-27B & Qwen3.6-35B-A3B & Nemotron-4B \\
\midrule
All KV heads at $e$ & 0.85 & 0.83 & 0.86 & 0.79 \\
\rowcolor{rowhi}\textbf{Values only at $e$} & \textbf{0.87} & \textbf{0.82} & \textbf{0.84} & \textbf{0.77} \\
Keys only at $e$ & 0.00 & \textminus{}0.02 & \textminus{}0.14 & 0.02 \\
Best single KV head/sum of single heads & 0.26/0.81 & 0.20/0.85 & 0.62/0.81 & 0.42/0.66 \\
Strongest single layer & 0.56 & 0.50 & 0.62 & 0.69 \\
All KV heads at $e{+}1$/at distractor labels & 0.06/0.00 & 0.13/0.00 & 0.11/0.00 & 0.16/0.00 \\
\midrule
Top-1 KV head (held-out) & 0.31 & 0.26 & 0.73 & 0.53 \\
\rowcolor{rowhi}\textbf{Top-4 KV heads (held-out)} vs.\ 4 random & \textbf{0.85}/0.22 & \textbf{0.75}/0.26 & \textbf{1.06}/0.48 & \textbf{0.80}/0.11 \\
\bottomrule
\end{tabular}
\end{table}

\begin{itemize}[leftmargin=1.4em,itemsep=2pt,topsep=2pt]
\item \textbf{Grouped-query head counts.} In the deepest four attention layers, Qwen3.5-9B has 16 KV heads (four query heads per KV head), 27B has 16 (six query heads each), 35B-A3B has eight (eight each), and Nemotron-4B has 32 (five each).
\item \textbf{Sparsity pattern.} In dense Qwen checkpoints, four held-out-ranked KV heads (mainly in the second-deepest attention layer) recover 75-85\% of the all-head effect, versus 22-26\% for four random heads. In 35B-A3B and Nemotron-4B, a single KV head carries over half of the effect. Results at $k=0$ match closely (all-head $0.79$-$0.87$; best single head $0.17$-$0.54$) and installing the same heads at distractor or random positions recovers $\le 0.003$.
\end{itemize}

\subsection{Swapped-binding test}
\label{app:binding}

\begin{figure}[!htbp]
\centering
\includegraphics[width=\textwidth]{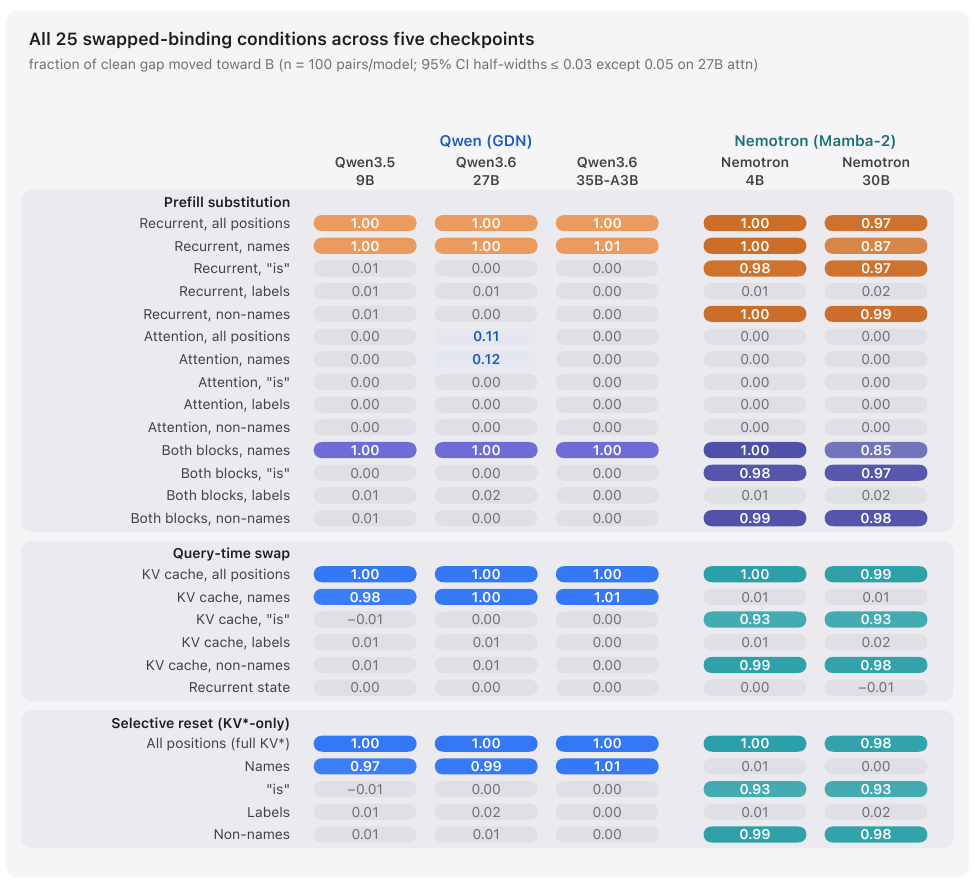}
\caption{All 25 swapped-binding conditions across five checkpoints ($n=100$ pairs per model). Each tile presents the fraction of the clean gap moved toward $B$ ($\mathbb{E}[m_A-m_P]/\mathbb{E}[m_A-m_B]$). Every condition $\ge 0.85$ reverses at least 95\% of pairs; every condition $\le 0.12$ reverses at most 8\%. 95\% pair-level bootstrap half-widths are $\le 0.03$ except $0.05$ on 27B attention prefill (all/names); Nemotron-30B recurrent prefill at the names is $0.87\,[0.84, 0.90]$.}
\label{fig:binding-all}
\end{figure}

\textbf{Takeaway.} \emph{All 25 prefill, swap, and selective-reset conditions split sharply at 0 vs.\ 1: Label entries carry $\le 0.02$ of the binding in every checkpoint, whereas entity bindings sit at the name tokens in Qwen and shift one token right to ``is'' in Nemotron (Fig.~\ref{fig:binding-all}).}

\begin{itemize}[leftmargin=1.4em,itemsep=2pt,topsep=2pt]
\item \textbf{Protocol.} In the native chat template (thinking disabled), contexts state ``The access label assigned to $E_1$ is $v_1$. The access label assigned to $E_2$ is $v_2$.'' and the query asks for $E_1$'s label. Context $B$ swaps only the two single-token names $E_1\leftrightarrow E_2$, keeping labels fixed ($n=100$ pairs passing $m_A>3$ and $m_B<-3$ from 300 candidates, seed 0; raw-text continuation fails clean filtering within $\sim 2$ logits). Clean mean margins are $+11.2$/$-13.5$ (9B), $+13.0$/$-12.2$ (27B), $+15.2$/$-13.6$ (35B-A3B), $+19.0$/$-18.5$ (Nemotron-4B), and $+20.2$/$-14.5$ (Nemotron-30B).
\item \textbf{Sharp bimodal split.} No condition across the entire $25\times 5$ matrix falls between $0.12$ and $0.84$. Swapping $B$'s clean KV entries at the names (Qwen: $0.98$-$1.01$) or ``is'' (Nemotron: $0.93$) transfers the binding just as cleanly as $\mathrm{KV}^\ast$-only, whereas label entries carry $\le 0.02$ despite lying inside the 4-token short-convolution window of each name.
\end{itemize}

\subsection{Arithmetic position controls}
\label{app:arith-position}

\textbf{Takeaway.} \emph{In one-digit arithmetic, the changed first operand $X$ lands in KV entries at $X$ and the following period (offset 1); entries at the second operand $Y$, the earliest position where a precomputed sum could appear, carry only $0.02$ (9B) or $0.09$ (27B) of the gap (Table~\ref{tab:arith-position}).}

\begin{table}[!htbp]
\caption{Arithmetic position controls on single-token $X$ pairs (Qwen3.5-9B $n=104$, Qwen3.6-27B $n=106$). Values are gap fraction (reversal \%); 95\% bootstrap half-widths are at most $0.04$. Offsets 2-5 each move $\le 0.002$ and reverse 0\% in both models.}
\label{tab:arith-position}
\centering\small
\setlength{\tabcolsep}{4.5pt}
\begin{tabular}{lcccc}
\toprule
& \multicolumn{2}{c}{Qwen3.5-9B ($n=104$)} & \multicolumn{2}{c}{Qwen3.6-27B ($n=106$)} \\
\cmidrule(lr){2-3}\cmidrule(lr){4-5}
Positions & Rec.\ prefill & $\mathrm{KV}^\ast$-only & Rec.\ prefill & $\mathrm{KV}^\ast$-only \\
\midrule
First operand $X$ & 1.00 (100\%) & 0.13 (1\%) & 1.00 (100\%) & 0.34 (21\%) \\
\rowcolor{rowhi}\textbf{Period after $X$ (offset 1)} & \textbf{0.70} (79\%) & \textbf{0.61} (71\%) & \textbf{0.42} (37\%) & \textbf{0.27} (13\%) \\
Offsets 4-5 (outside window) & 0.00 (0\%) & 0.00 (0\%) & 0.00 (0\%) & 0.00 (0\%) \\
Second operand $Y$/final period & 0.04/0.01 (0\%) & 0.02/0.00 (0\%) & 0.12 (8\%)/0.02 & 0.09/0.01 (0\%) \\
All positions except $X$ & 0.81 (99\%) & 0.71 (89\%) & 0.62 (71\%) & 0.49 (46\%) \\
All positions & 1.00 (100\%) & 0.97 (100\%) & 1.00 (100\%) & 0.93 (100\%) \\
$S^\ast$-only (reset $\mathrm{KV}$) & --- & 0.03 (0\%) & --- & 0.06 (0\%) \\
\bottomrule
\end{tabular}
\end{table}

\begin{itemize}[leftmargin=1.4em,itemsep=2pt,topsep=2pt]
\item \textbf{Protocol.} Contexts read ``The first number is $X$. The second number is $Y$.'' with five tokens separating $X$ and $Y$ (offsets 1-3 lie inside the kernel-4 short convolution; offsets 4-5 lie beyond it). Clean mean margins are $+5.50$/$-5.72$ (9B) and $+4.77$/$-4.90$ (27B).
\item \textbf{Clean KV matches $\mathrm{KV}^\ast$ and bounds precomputed sums.} Clean $B$ KV entries result in the exact same $X$/non-$X$ split ($0.13/0.71$ in 9B; $0.34/0.49$ in 27B). Single-position effects at $Y$ bound what anything written there can do on its own, though non-additivity means all non-$X$ positions together exceed the sum of individual positions.
\end{itemize}

\subsection{Convolution and matrix-state carries}
\label{app:carry}

\begin{figure}[!htbp]
\centering
\includegraphics[width=\textwidth]{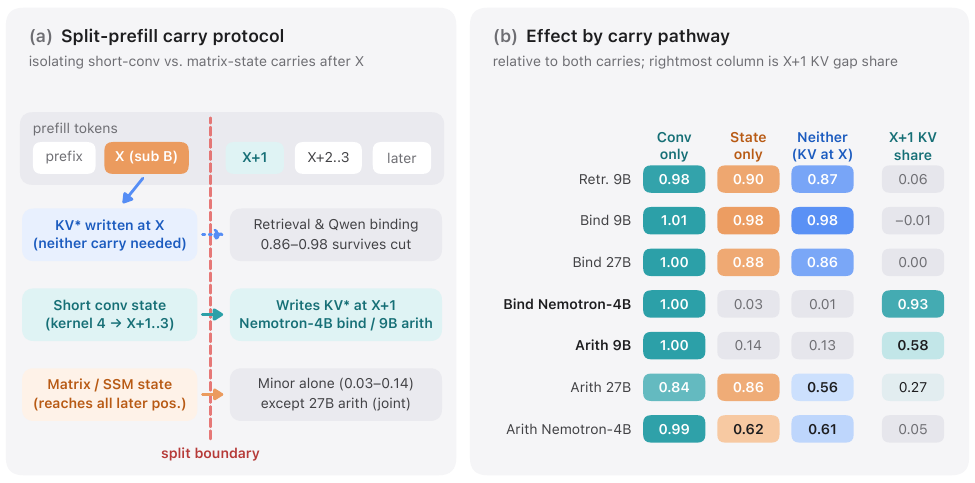}
\caption{Split-prefill carry decomposition ($n=100$-$106$ pairs). \textbf{(a)}~Mechanism: After substituting $B$'s recurrent-block output at $X$, prefill splits immediately after $X$, thus the kernel-4 short convolution state and the recurrent matrix/SSM state cross independently. \textbf{(b)}~Answer-margin effect relative to carrying both states (95\% bootstrap half-widths $\le 0.05$), with the rightmost column showing the clean-gap fraction moved by $\mathrm{KV}^\ast$ at $X{+}1$ alone (under both carries). Bold row labels and teal $X{+}1$ tiles highlight the two convolution-driven $X{+}1$ shifts.}
\label{fig:carry-mechanism}
\end{figure}

\textbf{Takeaway.} \emph{Splitting prefill immediately after the substituted token $X$ shows that one-token-right writes (Nemotron-4B binding at ``is'' and 9B arithmetic at the period) travel through the kernel-4 short convolution, not the recurrent matrix or state-space model (SSM) state (Fig.~\ref{fig:carry-mechanism}).}

\begin{itemize}[leftmargin=1.4em,itemsep=2pt,topsep=2pt]
\item \textbf{Three distinct regimes.} (i)~\emph{Written directly at $X$:} In 9B exact retrieval and Qwen 9B/27B binding, cutting \emph{both} recurrent carries leaves $0.86$-$0.98$ of the effect intact because the shift already landed in $\mathrm{KV}^\ast_X$. (ii)~\emph{Short-convolution shift to $X{+}1$:} In Nemotron-4B binding and 9B arithmetic, carrying only the convolution maintains $1.00$ of the effect and writes $0.96$/$0.59$ into $\mathrm{KV}^\ast_{X+1}$, whereas carrying only the matrix/SSM state drops $\mathrm{KV}^\ast_{X+1}$ to $0.00$. (iii)~\emph{Joint carry:} Qwen3.6-27B arithmetic is the only exception, where $\mathrm{KV}^\ast_{X+1}$ moves $0.27$ with both carries versus $0.07$ (convolution only) and $0.11$ (matrix state only).
\item \textbf{Numerical check.} Split and unsplit runs agree within $0.002$ of the gap on average (mean per-pair margin difference $0.03$-$0.17$ logits; max $0.63$, except one Nemotron-4B binding pair at $0.85$). Because the split sits at one boundary, changes pushed by the convolution into the matrix state at $X{+}1\text{-}X{+}3$ count as convolution carry.
\end{itemize}

%% file: sections/appendix_longctx_binding.tex
\section{Long contexts, two-hop routing, and binding load}
\label{app:longctx-binding}\label{app:longctx}\label{app:probe}\label{app:ctxlen}

This appendix examines how KV retention and residual recurrent-state shares behave across 2k-8k-token contexts, multi-hop dependencies, and high binding loads.

\subsection{Long contexts across five checkpoints}
\label{app:longctx-sweep}

\begin{figure}[!htbp]
\centering
\includegraphics[width=\textwidth]{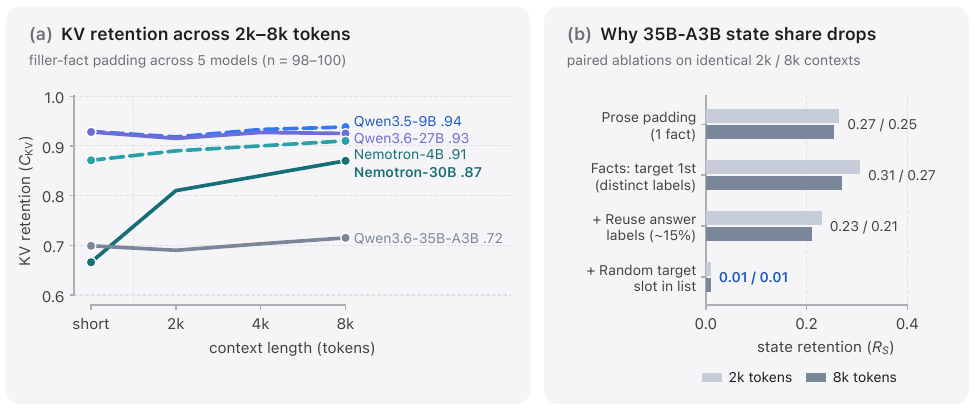}
\caption{Long-context selective resets ($n=98$-$100$ pairs per point; 95\% bootstrap half-widths $\le 0.015$). \textbf{(a)}~KV retention ratio $C_{\mathrm{KV}}$ under filler-fact padding across 2k-8k tokens against each checkpoint's short-context baseline (Table~\ref{tab:lifecycle-arch-main}). \textbf{(b)}~Paired ablations on identical 2k and 8k contexts in Qwen3.6-35B-A3B showing how answer-label reuse ($\sim 15\%$ of distractors) and random target placement drive $R_S$ from $0.27$-$0.31$ down to $0.01$.}
\label{fig:longctx-curves}
\end{figure}

\textbf{Takeaway.} \emph{Across 2k-8k tokens of prose or competing facts, KV retention $C_{\mathrm{KV}}$ stays flat or rises in every checkpoint (even climbing from $0.67$ to $0.87$ in Nemotron-30B), whereas the MoE 35B-A3B state share nearly disappears once the target fact sits at a random slot among competing facts (Fig.~\ref{fig:longctx-curves}).}

\begin{itemize}[leftmargin=1.4em,itemsep=2pt,topsep=2pt]
\item \textbf{Consistent KV dominance across lengths.} On Qwen3.5-9B, prose and filler-fact padding at 2k/4k/8k tokens maintain $C_{\mathrm{KV}}=0.92$-$0.94$ ($R_S=0.055$-$0.079$, $|J/D|\le 0.008$), 100/0\% $\mathrm{KV}^\ast$-only/$S^\ast$-only flips, and $0.78$-$0.84$ recovery from the evidence token $e$ alone. Qwen3.6-27B ($C_{\mathrm{KV}}=0.90$-$0.93$) and 35B-A3B ($0.69$-$0.73$) preserve their short-context values, with $\mathrm{KV}^\ast$-only maintaining 95-100\% of pairs following $B$, $S^\ast$-only $\le 6\%$, and $e$ alone carrying 68-82\% (27B) and 82-91\% (35B-A3B) of the $\mathrm{KV}^\ast$-only effect. Nemotron-4B and Nemotron-30B reach $C_{\mathrm{KV}}=0.89/0.90/0.91$ and $0.81/0.84/0.87$ at 2k/4k/8k tokens (98-100\% and 94-96\% $\mathrm{KV}^\ast$-only; $\le 2\%$ $S^\ast$-only).
\item \textbf{Why target placement governs MoE state share.} Placing the target first with distinct labels preserves 35B-A3B's $R_S=0.27$-$0.31$; reusing $y_A,y_B$ in filler facts lowers $R_S$ to $0.21$-$0.23$ (paired $\Delta = -0.07$/$-0.06$), and also randomizing target position drops $R_S$ to $0.01$ ($C_{\mathrm{KV}}=0.99$-$1.00$, paired $\Delta = -0.22$/$-0.20$; $n=95$-$97$). In 9B, the same changes drop $R_S$ from $0.05$-$0.08$ to $0.00$. In fixed-length 99-token controls (24 sentences, fixed target position, 0-23 access-label distractors), MoE $R_S$ remains $0.18$-$0.23$ (vs.\ $\sim 0.04$ dense), though clean-filter pass rate drops from $\sim 0.9$ to $0.5$.
\item \textbf{Protocol details.} Qwen runs prefill in 2,048-token chunks with FP32 contribution sums (exact no-op; split vs.\ joined $\le 0.28$ logits; BF16 check matches $C_{\mathrm{KV}}=0.933$). In 35B-A3B, non-batch-invariant MoE prefill shifts shared-prefix margins by up to $\sim 1.5$ logits against 22-27-logit prefill effects. Nemotron runs prefill in one pass with the Nemotron tokenizer (at 8k, Nemotron-4B pools seed 0 and seed 1 to reach $n=100$ passing pairs out of 532 candidates).
\end{itemize}

\subsection{Two-hop retrieval and routing}
\label{app:twohop}

\begin{figure}[!htbp]
\centering
\includegraphics[width=\textwidth]{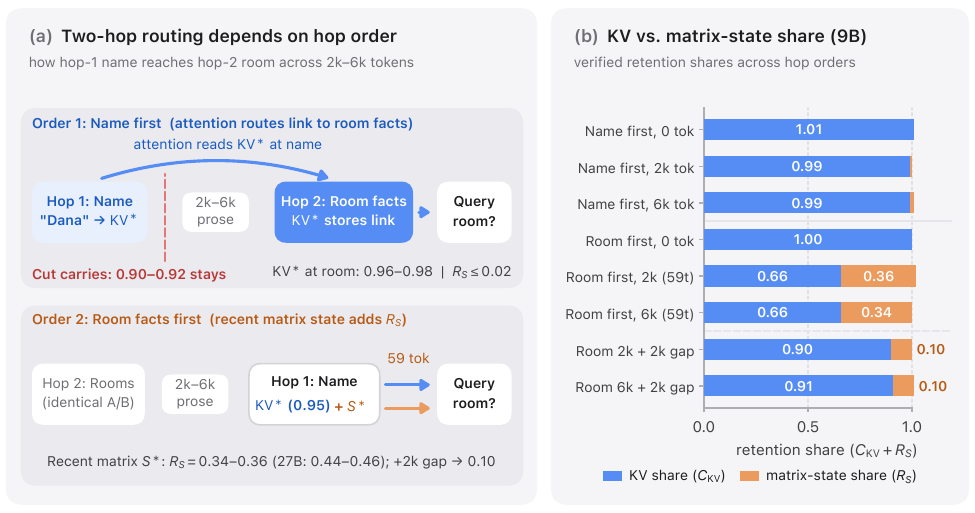}
\caption{Two-hop retrieval mechanism and retention breakdown on Qwen3.5-9B ($n=64$-$81$ pairs per cell, $\tau=1$; 95\% bootstrap half-widths $\le 0.03$). \textbf{(a)}~Causal routing across 2k-6k tokens of intervening prose: In \emph{Name first}, cutting both recurrent carries after the name preserves $0.90$-$0.92$ of the effect and every reversal (81/81 at 2k, 73/73 at 6k), showing that Hop~2 reads the name via attention and stores the link in room-fact KV entries ($0.96$-$0.98$ of $\mathrm{KV}^\ast$-only). In \emph{Room facts first}, the name sits $\sim 59$ tokens before the query, adding a matrix-state share $R_S$. \textbf{(b)}~Verified $C_{\mathrm{KV}}$ and $R_S$ across hop orders and post-name gap control ($+2$k tokens before the query drops $R_S$ from $0.34$-$0.35$ to $0.10$).}
\label{fig:twohop-mechanism}
\end{figure}

\textbf{Takeaway.} \emph{Hop order determines where the two-hop link is stored and whether the recent matrix state contributes: When the manager's name appears first, attention reads $\mathrm{KV}^\ast_{\mathrm{name}}$ across 2k-6k tokens (even with all recurrent carries cut) and writes the link into the room-fact KV entries; when room facts come first, the recent name leaves both a KV write ($0.95$) and a decaying matrix-state share (Fig.~\ref{fig:twohop-mechanism}).}

\begin{itemize}[leftmargin=1.4em,itemsep=2pt,topsep=2pt]
\item \textbf{Protocol.} Contexts state ``The manager of Project Kestrel is Dana Whitfield.'' (hop 1) and two room facts ``Dana Whitfield works in room 4.''/``Omar Castell works in room 7.'' (hop 2), separated by 0, 2k, or 6k tokens of unrelated prose ($A,B$ change only the manager name; clean threshold $\tau=1$ retains 141-150/150 pairs, matching $\tau=3$ at distance 0). Changing the room number instead reproduces single-hop retrieval ($C_{\mathrm{KV}}=0.99$-$1.00$ on 9B, $0.97$-$1.00$ on 27B, $0.94$-$0.95$ on 35B-A3B).
\item \textbf{Carry split in Name-first order.} Substituting recurrent contributions only at the manager's name reproduces $1.00$ of full prefill (attention there: $0.01$-$0.02$). At 2k/6k tokens, cutting both carries leaves $0.90/0.92$ of the effect (0.66 at distance 0 where a room fact immediately follows and the convolution adds $+0.31$). Each room-fact sentence carries $0.47$-$0.51$ of $\mathrm{KV}^\ast$-only, whereas the name carries $0.01$.
\item \textbf{Matrix-state recency \& replication.} In Room-facts-first order (9B), keeping only the modified matrix state accounts for all of $R_S$ ($0.37/0.35$), whereas the convolution state accounts for none ($-0.01$); extending the final filler to $\sim 2,054$ tokens cuts $R_S$ to $0.10$ ($C_{\mathrm{KV}}=0.90$-$0.91$, paired $\Delta = -0.25$/$-0.23$, $n=39/46$). Qwen3.6-27B replicates both orders ($n=137$-$145$), with an even larger recency state share in Room-facts-first ($R_S=0.44$-$0.46$, $S^\ast$-only maintaining 31-35\% following $B$, the largest dense-model state share observed). 35B-A3B passes cleanly mostly on Name-first (21-41\% pass rate), where room-fact sentences again carry $0.45$-$0.53$ each.
\end{itemize}

\subsection{Representations and binding load}
\label{app:probe-details}

\begin{figure}[!htbp]
\centering
\includegraphics[width=\textwidth]{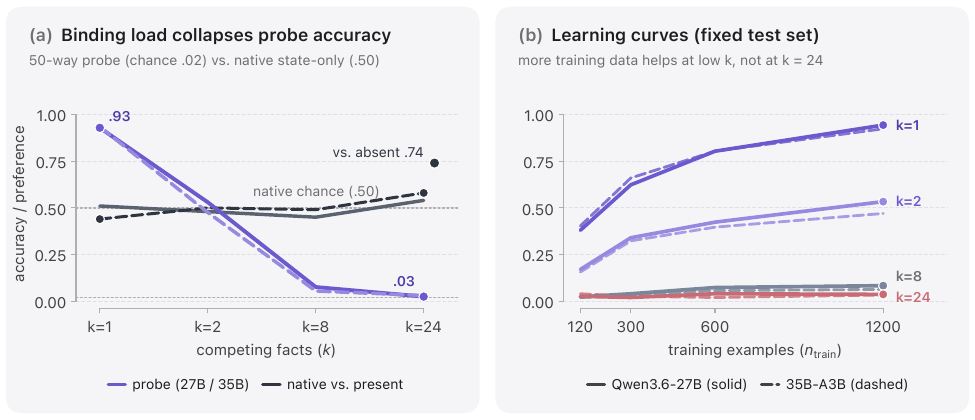}
\caption{Representations and binding load on post-prefill matrix states (layer 49/64 of Qwen3.6-27B and layer 30/40 of 35B-A3B). \textbf{(a)}~50-way queried-label probe accuracy (chance $.02$; 95\% bootstrap half-widths $\le 0.03$) versus native state-only pairwise preference against a present distractor (chance $.50$; half-widths $\le 0.06$, separate protocol with KV zeroed); star marks 35B-A3B native preference against an \emph{absent} label at $k=24$ ($.74\,[.69,.79]$; 27B is $.58\,[.52,.63]$). \textbf{(b)}~Fixed-test learning curves ($n_{\mathrm{train}}=120\to 1200$): Scaling data lifts $k=1$ from $.38/.40$ to $.94/.92$ but leaves $k=24$ flat near chance ($.03$-$.04$).}
\label{fig:probe-binding}
\end{figure}

\textbf{Takeaway.} \emph{Linear probes decode isolated labels from recurrent matrix states with 100\% held-out accuracy, but collapse to near-chance ($0.025$-$0.031$) as competing facts increase to $k=24$, even as training data scales $10\times$, whereas native state-only readouts stay near chance against present distractors (Fig.~\ref{fig:probe-binding}).}

\begin{itemize}[leftmargin=1.4em,itemsep=2pt,topsep=2pt]
\item \textbf{Isolated labels generalize cleanly.} On all $40\times 13$ entity-label pairs ($n=520$, five entity-disjoint folds, fold-local 256-component principal component analysis + $L_2$ logistic regression), dense 27B and MoE 35B-A3B reach $1.000/1.000$ accuracy versus $0.067/0.062$ shuffled (chance $.077$); with 50 labels ($n=2000$), both reach $.999$.
\item \textbf{Nonlinear probe \& residual information.} Under binding load ($n=1500$ per $k$, 50 labels, randomized target slot, Adam 500 steps), a two-layer ReLU MLP (128 hidden units, $n=300$ control) changes selectivity by $\le 0.02$. Against an \emph{absent} label at $k=24$, the native state-only preference remains above chance ($.58$ dense, $.74$ MoE; MoE present-label preference $.58$ is also slightly above chance), showing that probe collapse reflects binding interference rather than complete loss.
\item \textbf{Prose-only length controls.} Padding one fact with unrelated prose (240-8,106 tokens, $n=40$) preserves 97.5-100\% KV flips and 0\% state flips ($O=0.84/0.81/0.80$ dense; $0.53/0.43/0.45$ MoE). A 9B filler-fact sweep (70-8,200 tokens, $n=30$) maintains 100/0\% flips whereas $O$ rises from $.89$ to $.99$.
\end{itemize}

%% file: sections/appendix_natural_language.tex
\section{Natural-language replication, failure modes, and cache operations}
\label{app:natural}

This appendix evaluates complete-answer replication on SQuAD, multi-step reasoning, dialogue, and long-form biographies, highlights qualitative failure modes, tests intermediate-state transfer into answer-free suffixes, and details local cache editing and KV quantization.

\subsection{Complete-answer replication on SQuAD}
\label{app:multitoken}

\textbf{Takeaway.} \emph{On the four primary checkpoints, $\mathrm{KV}^\ast$-only preserves 93.7-98.2\% of complete SQuAD answers (61.4\% on Nemotron-30B, 88\% of its prefill rate), whereas $S^\ast$-only produces 0.0\% on all five checkpoints despite shifting sequence log-probabilities by 2.2-5.8 nats (Table~\ref{tab:multitoken-main}).}

\begin{table}[!htbp]
\caption{Unified SQuAD complete-answer results across all five checkpoints (200 fixed pairs for Qwen; 188 token-aligned pairs for Nemotron). Left: source-answer EM (\%) on each model's clean-correct subset (common 9B/27B intersection $n=162$: $\mathrm{KV}^\ast$-only $98.8/98.1\%$, $S^\ast$-only $0.0/0.0\%$, attention prefill $1.2/3.1\%$; 95\% Wilson half-widths $\le 4\%$ for primary models, $\le 7\%$ for Nemotron-30B). Right: full-pool sequence-margin shift $D$ (nats) and retention ratios with 95\% bootstrap half-widths $\le 0.012$.}
\label{tab:multitoken-main}\label{tab:multitoken-all}\label{tab:multitoken-retention}
\centering\footnotesize
\setlength{\tabcolsep}{3.2pt}
\begin{tabular}{@{}lccccccccc@{}}
\toprule
& \multicolumn{5}{c}{Clean-correct source EM (\%)} & \multicolumn{4}{c}{Full-pool sequence $\Delta g$ retention} \\
\cmidrule(lr){2-6}\cmidrule(lr){7-10}
Model & $n_{\mathrm{cc}}$ & Prefill & $\mathrm{KV}^\ast$-only & $S^\ast$-only & Attn.\ pre. & $D$ (nats) & $C_{\mathrm{KV}}$ & $R_S$ & $J/D$ \\
\midrule
Qwen3.5-9B & 168 & 100.0 & \textbf{97.6} & 0.0 & 1.2 & 37.40 & 0.972 & 0.059 & +0.032 \\
Qwen3.6-27B & 170 & 100.0 & \textbf{98.2} & 0.0 & 2.9 & 34.36 & 0.984 & 0.066 & +0.050 \\
Qwen3.6-35B-A3B & 158 & 99.4 & \textbf{94.9} & 0.0 & 0.0 & 35.92 & 0.875 & 0.161 & +0.036 \\
Nemotron-4B & 158 & 99.4 & \textbf{93.7} & 0.0 & 0.0 & 39.34 & 0.906 & 0.108 & +0.014 \\
Nemotron-30B & 158 & 69.6 & \textbf{61.4} & 0.0 & 0.0 & 31.37 & 0.859 & 0.110 & \textminus{}0.031 \\
\bottomrule
\end{tabular}
\end{table}

\begin{itemize}[leftmargin=1.4em,itemsep=2pt,topsep=2pt]
\item \textbf{Matched-passage pool \& scoring.} Each pair replaces one 2-5-token proper name in a distinct SQuAD v2 passage ($\le 384$ tokens; 185 people, seven cities, five companies, two universities, one country; 57/79/46/18 answers of 2/3/4/5 tokens) while preserving entity type and exact token lengths. Greedy decoding runs in the native chat template (thinking disabled, \texttt{Answer:} prefix, max 24 tokens). Teacher-forced sequence margin is $g(M)=\log P(y_B\mid M,q)-\log P(y_A\mid M,q)$ and $\Delta g = g(M)-g(M_{AA})$. Under the Nemotron tokenizer, 80 non-aligned replacements are re-drawn from the same entity-type pool and 12 unalignable pairs are skipped ($n=188$, not paired with Qwen); blank lines merged at passage end are moved into the context without altering prompt text.
\item \textbf{Full-pool EM, F1, and probability shifts.} On all 200 pairs, $\mathrm{KV}^\ast$-only source EM tracks clean-$B$ EM closely: $84.0$ vs.\ $85.0\%$ (9B; F1 $90.0$ vs.\ $90.4\%$), $85.0$ vs.\ $87.5\%$ (27B; F1 $90.3$ vs.\ $91.5\%$), $78.0$ vs.\ $82.0\%$ (35B-A3B), and $80.9$ vs.\ $85.6\%$ (Nemotron-4B, $n=188$). Query-time KV-cache swaps match $\mathrm{KV}^\ast$-only ($84.0/84.5\%$ on 9B/27B), whereas state swaps and $S^\ast$-only yield $0.0\%$ source EM (base EM $89.5$-$100\%$) even while shifting $g$ by $2.21/2.28/5.77$ nats (9B/27B/35B-A3B). Attention prefill results in $\Delta g = 10.10/11.98/3.57/0.32/0.94$ nats with $\le 2.5\%$ source EM.
\item \textbf{Human-audited count control.}\label{app:squadex} On a separate 100-pair human-audited SQuAD set changing a single-token number word ($|m|>1$, global top-1), Qwen3.5-9B reproduces $\Ekv=17.99$, $\Es=0.68$, $O=0.93$, and 100/0\% flips across query-time swaps, prefill, and selective resets.
\end{itemize}

\subsection{Reasoning chains, dialogue, and long-form generation}
\label{app:generation}

\textbf{Takeaway.} \emph{Across multi-step arithmetic chains, multi-turn corrected dialogue, and 200-word five-attribute biographies, $\mathrm{KV}^\ast$-only transfers 98.5-100\% of outputs on all four primary checkpoints whereas $S^\ast$-only transfers 0.0\% (Table~\ref{tab:generation}).}

\input{sections/generation_examples.tex}

\begin{table}[!htbp]
\caption{Extended generation across all five checkpoints. Each cell lists $\mathrm{KV}^\ast$-only/$S^\ast$-only transfer (\%) and sequence-level $C_{\mathrm{KV}}$ ($n_{\mathrm{cc}}$ clean-correct pairs per task). Reasoning and dialogue score final-answer EM; biographies score the mean share of mentioned attributes from $B$. On Qwen3.5-9B, query-time KV/state swaps match $\mathrm{KV}^\ast$-only/$S^\ast$-only ($100/0\%$, $100/0\%$, $99.8/0\%$), attention prefill transfers $0.0/2.9/0.8\%$, $D=50.85/35.91/91.57$ nats, $R_S=0.009/0.023/0.077$, and $|J/D|\le 0.004$. All 95\% $C_{\mathrm{KV}}$ bootstrap half-widths are $\le 0.01$.}
\label{tab:generation}
\centering\footnotesize
\setlength{\tabcolsep}{3.5pt}
\begin{tabular}{@{}lcccccc@{}}
\toprule
& \multicolumn{2}{c}{Reasoning chains} & \multicolumn{2}{c}{Multi-turn dialogue} & \multicolumn{2}{c}{200-word biographies} \\
\cmidrule(lr){2-3}\cmidrule(lr){4-5}\cmidrule(lr){6-7}
Model & $\mathrm{KV}^\ast$/$S^\ast$ ($n$) & $C_{\mathrm{KV}}$ & $\mathrm{KV}^\ast$/$S^\ast$ ($n$) & $C_{\mathrm{KV}}$ & $\mathrm{KV}^\ast$/$S^\ast$ ($n$) & $C_{\mathrm{KV}}$ \\
\midrule
Qwen3.5-9B & \textbf{100}/0\% (169) & 0.989 & \textbf{100}/0\% (480) & 0.976 & \textbf{99.8}/0\% (240) & 0.919 \\
Qwen3.6-27B & \textbf{100}/0\% (170) & 0.991 & \textbf{100}/0\% (480) & 0.965 & \textbf{100}/0\% (240) & 0.937 \\
Qwen3.6-35B-A3B & \textbf{100}/0\% (169) & 0.986 & \textbf{98.5}/0\% (479) & 0.902 & \textbf{100}/0\% (240) & 0.809 \\
Nemotron-4B & \textbf{100}/0\% (180) & 0.977 & \textbf{100}/0\% (480) & 0.970 & \textbf{99.6}/0\% (240) & 0.839 \\
\midrule
Nemotron-30B & \textbf{100}/0\% (179) & 0.989 & 76.4/0\% (478) & 0.882 & 63.9/0.2\% (240) & 0.670 \\
\bottomrule
\end{tabular}
\end{table}

\begin{itemize}[leftmargin=1.4em,itemsep=2pt,topsep=2pt]
\item \textbf{Task designs.} Fig.~\ref{fig:generation-examples} shows one item per task. \emph{Reasoning} uses 180 fixed 3-4-step word problems changing one equal-digit operand (max 384 tokens; $\Delta g$ scores clean $A/B$ chains). \emph{Dialogue} tests 120 items $\times$ 4 cells ($N\in\{2,8\}$ filler exchanges, with or without a later correction; 138-678 tokens). \emph{Biographies} use 240 five-attribute profiles asking for a 120-180-word biography (average $\sim 200$ words, max 320 tokens; Nemotron draws 240 tokenizer-aligned pairs from the same generator).
\item \textbf{Consistency \& Nemotron-30B exceptions.} On the four primary checkpoints, every reasoning chain uses only $B$'s operand, dialogue never outputs an outdated value, and 99.2\% of 9B biographies mention all five of $B$'s attributes without mid-text drift ($R_S=0.148$ in 35B-A3B biographies without altering output attributes). Only Nemotron-30B diverges on dialogue (full prefill reaches 83\%; $\mathrm{KV}^\ast$-only results in 76.4\% $B$, 18\% outdated value, 5\% $A$) and biographies (full prefill 97.5\% vs.\ $\mathrm{KV}^\ast$-only 63.9\%, 33.1\% $A$).
\item \textbf{Decoding \& numeric checks.} Nemotron writes the Mamba-2 state back per generated token in reasoning/biographies (96-100\% argmax match with uninterrupted forward passes; mismatches occur only at $\le 0.25$-logit near-ties). No-op replacements stay within $2\%$ of $D$ (dense) and $6\%$ (MoE, due to non-batch-invariant routing).
\end{itemize}

\par\medskip\noindent
\begin{minipage}{\linewidth}
\textbf{Qualitative failure modes across natural-language tests.} Fig.~\ref{fig:failure-modes} illustrates the three recurring failure modes observed when KV transfer is incomplete or restricted to too few layers (Nemotron-30B SQuAD/dialogue, and Qwen local cache edits restricted to the deepest four layers in Appendix~\ref{app:apply}).
\input{sections/failure_modes_card.tex}
\end{minipage}

\subsection{Intermediate state into new suffix KV entries}
\label{app:state-suffix}

\textbf{Takeaway.} \emph{Swapping an intermediate recurrent state and keeping only the KV entries it writes for an answer-free suffix of $L=16$ or $64$ tokens produces 0/120 source answers and near-zero $\Delta g$ ($\le 0.005$ nats), confirming that a swapped state cannot populate downstream KV memory after the fact (Table~\ref{tab:state-suffix}).}

\input{sections/state_suffix_example.tex}

\begin{table}[!htbp]
\caption{Intermediate-state transfer ($n=120$ pairs/model/length; 100\% clean accuracy). Values are paired $\Delta g$ in nats with 95\% bootstrap intervals. Every condition yields $0/120$ source-answer EM (Wilson 95\% CI $[0,3.1]\%$).}
\label{tab:state-suffix}
\centering\small
\setlength{\tabcolsep}{5pt}
\begin{tabular}{llcc}
\toprule
Model & Suffix length $L$ & Suffix KV only & Final state only \\
\midrule
Qwen3.5-9B & 16/64 & \textminus{}.004\,[\textminus{}.017,.009]/.005\,[\textminus{}.008,.018] & 1.61\,[1.50,1.73]/1.54\,[1.44,1.65] \\
Qwen3.6-27B & 16/64 & .001\,[\textminus{}.012,.015]/\textminus{}.003\,[\textminus{}.015,.011] & 1.16\,[1.08,1.23]/1.06\,[1.00,1.13] \\
\bottomrule
\end{tabular}
\end{table}

\begin{itemize}[leftmargin=1.4em,itemsep=2pt,topsep=2pt]
\item \textbf{Controls \& precision bound.} Contrasting $B$ against the same-answer prefix $C$ (Fig.~\ref{fig:state-suffix-example}) results in 95\% intervals that include zero everywhere except 9B at $L=64$ ($-.015$ nats). Full modified-cache effects match final-state-only within $.01$ nats ($L=0$: $1.61$ for 9B, $1.23$ for 27B). Because split vs.\ uninterrupted BF16 prefill differs by up to $.25$ nats, these tiny suffix values rule out answer-changing transfer rather than sub-0.25-nat fine-grained leakage.
\end{itemize}

\subsection{Cache editing and KV quantization}
\label{app:apply}

Both applications evaluate greedy complete answers on the fixed SQuAD pool (200 Qwen/188 Nemotron pairs, 1 A100 80GB; \texttt{run\_edit\_pair} and \texttt{run\_quant\_pair} in \texttt{src/hybridcache/supplement.py}).

\paragraph{Local cache editing.}
\emph{Overwriting only the edited span plus the next token (median four tokens vs.\ 103 re-prefilled) with stale recurrent state $S_A$ achieves 84-93\% complete edited-answer EM across all five checkpoints, against 0\% for random positions (Table~\ref{tab:edit-all}).}

\begin{table}[!htbp]
\caption{Local cache editing on SQuAD: complete source-answer EM (\%) on clean-correct pairs ($n=158$-$172$). All 95\% Wilson half-widths are at most $6.5\%$ (at most $2.4\%$ for 0\% rows).}
\label{tab:edit-all}
\centering\small
\setlength{\tabcolsep}{4pt}
\begin{tabular}{lccccc}
\toprule
KV entries installed from $B$ & 9B & 27B & 35B-A3B & Nemotron-4B & Nemotron-30B \\
\midrule
None/Random positions (same count) & 0.0 & 0.0 & 0.0 & 0.0 & 0.0 \\
All entries, stale state & 98.2 & 97.7 & 92.4 & 94.3 & 93.7 \\
Edited tokens (median 3) & 89.2 & 91.9 & 86.7 & 84.2 & 79.1 \\
\rowcolor{rowhi}\textbf{Edited tokens + next token (median 4)} & \textbf{92.8} & \textbf{93.0} & \textbf{84.2} & \textbf{88.0} & \textbf{84.8} \\
Edited tokens, deepest four layers only & 60.5 & 34.9 & 69.0 & 84.2 & 57.6 \\
Edited tokens, fresh state $S_B$ & 91.6 & 94.2 & 94.3 & 94.3 & 91.8 \\
\bottomrule
\end{tabular}
\end{table}

\begin{itemize}[leftmargin=1.4em,itemsep=2pt,topsep=2pt]
\item \textbf{Margins, stale-state cost, and deepest-four drift.} Full-pool $\Delta g$ recovery is $0.94/0.97/0.88/0.87/0.85$ ($0.96$-$1.01$ with fresh $S_B$). Fresh state adds only $\sim 2$ points on dense Qwen but $8$-$13$ points on models with lower SQuAD $C_{\mathrm{KV}}$. Editing only the deepest four layers drops EM to 35-69\% (excluding Nemotron-4B, which has only four attention layers; even though $\Delta g$ ratios exceed 1.26-1.40), with 59-88\% of failures starting with $B$'s first word and then drifting (Fig.~\ref{fig:failure-modes}).
\item \textbf{Structured-task edit windows.} Adding the next token to clean-KV swaps lifts swapped-binding gap transfer as $0.01\to 0.98/0.94$ in Nemotron-4B/30B ($0.98$-$1.00$ across all five models; random $\le 0.005$), and lifts arithmetic gap transfer as $0.13\to 0.94$ (9B, 100\% flips) and $0.34\to 0.84$ (27B, 96\% flips; $0.97/0.93$ when also updating $Y$).
\end{itemize}

\begin{figure}[!htbp]
\centering
\includegraphics[width=\textwidth]{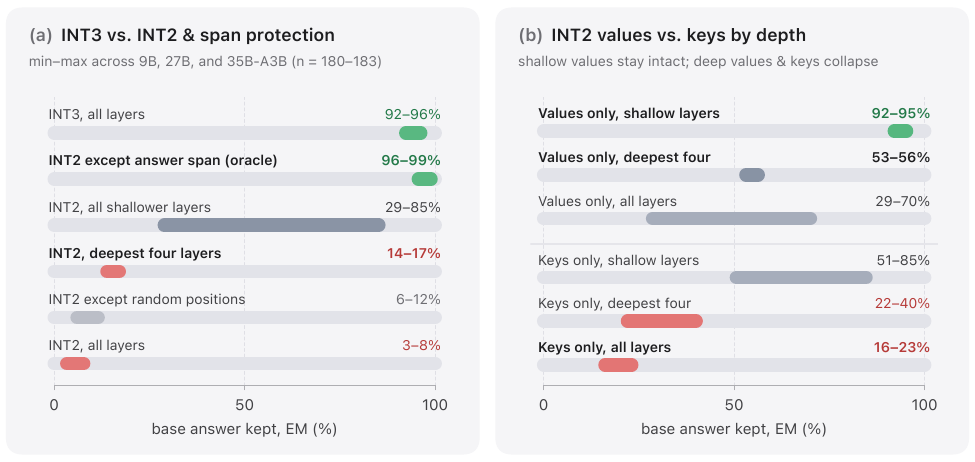}
\caption{Grouped per-token KV quantization on base-correct SQuAD passages across three Qwen checkpoints ($n=180$-$183$, recurrent state in BF16). \textbf{(a)}~INT3 stays high everywhere, INT2 collapses on deep or all layers; protecting only the known answer span (oracle) recovers 96-99\% EM. \textbf{(b)}~Separating INT2 keys from values reveals that shallow values are nearly insensitive (92-95\% EM) whereas deep values drop to 53-56\%, mirroring head-level value localization (Appendix~\ref{app:heads}).}
\label{fig:quant-kv}
\end{figure}

\paragraph{Layerwise and tensor-split KV quantization.}
\emph{INT3 preserves 92-99\% EM everywhere, whereas INT2 collapses on the deepest four layers (14-17\%), driven by value quantization in deep layers (53-56\%) whereas shallow values stay almost lossless (92-95\%; Fig.~\ref{fig:quant-kv} and Table~\ref{tab:quant-all}).}

\begin{table}[!htbp]
\caption{Complete KV quantization breakdown: base-answer EM (\%) on base-correct SQuAD passages ($n=183/180/182$). Grouped INT-$b$ uses per-token absmax over the head dimension; recurrent state and query compute remain BF16. All 95\% Wilson half-widths are at most $7.3\%$ ($\le 3.5\%$ above 92\% or below 8\%).}
\label{tab:quant-all}
\centering\footnotesize
\setlength{\tabcolsep}{3pt}
\begin{tabular}{@{}lccc@{\hspace{10pt}}lccc@{}}
\toprule
Joint K+V/Oracle span & 9B & 27B & 35B-A3B & Keys vs.\ Values alone & 9B & 27B & 35B-A3B \\
\midrule
INT3, all layers & 92.3 & 93.9 & 96.2 & INT3 keys/values (all) & 94.5/97.3 & 97.2/98.3 & 94.5/96.2 \\
INT3, shallow/deep-4 & 97.3/94.0 & 98.9/95.6 & 98.9/96.2 & INT2 keys, all layers & 23.0 & 16.1 & 23.1 \\
INT2, all layers & 3.3 & 3.9 & 7.7 & INT2 values, all layers & 39.3 & 70.0 & 28.6 \\
INT2, shallow layers & 72.1 & 28.9 & 85.2 & INT2 keys, shallow & 80.3 & 50.6 & 84.6 \\
\cellcolor{rowhi}\textbf{INT2, deepest four} & \cellcolor{rowhi}\textbf{14.2} & \cellcolor{rowhi}\textbf{16.7} & \cellcolor{rowhi}\textbf{14.3} & \cellcolor{rowhi}\textbf{INT2 values, shallow} & \cellcolor{rowhi}\textbf{92.3} & \cellcolor{rowhi}\textbf{95.0} & \cellcolor{rowhi}\textbf{94.5} \\
\cellcolor{rowhi}\textbf{INT2, except span} & \cellcolor{rowhi}\textbf{98.9} & \cellcolor{rowhi}\textbf{98.9} & \cellcolor{rowhi}\textbf{95.6} & INT2 keys, deep-4 & 36.6 & 40.0 & 22.0 \\
INT2, except span+1 & 99.5 & 99.4 & 95.1 & \cellcolor{rowhi}\textbf{INT2 values, deep-4} & \cellcolor{rowhi}\textbf{55.7} & \cellcolor{rowhi}\textbf{56.1} & \cellcolor{rowhi}\textbf{53.3} \\
INT2, except random & 6.0 & 9.4 & 11.5 & \multicolumn{4}{l@{}}{\scriptsize\color{gray}$\Delta\log P$: $-7.1$/$-7.1$/$-6.9$ (all), $-8.5$/$-7.0$/$-7.9$ (deep-4)} \\
\bottomrule
\end{tabular}
\end{table}

\begin{itemize}[leftmargin=1.4em,itemsep=2pt,topsep=2pt]
\item \textbf{Key-quantization note \& oracle bound.} Per-token INT2 key quantization degrades every layer group (16-23\% all layers), consistent with \citet{liu2024kivi}, who show keys exhibit channel outliers better suited to per-channel quantization; part of key sensitivity may thus reflect our per-token scheme. Protecting only the answer span on all 200 pairs slightly exceeds uncompressed BF16 EM (94.5-98.0\% vs.\ 90.0-91.5\%), likely by suppressing competing names elsewhere in the passage. As an implementation check, applying our separate key-only and value-only quantization paths sequentially produces the exact same quantized tensors and outputs as joint K+V quantization.
\end{itemize}

%% file: sections/generation_examples.tex
\begingroup
\definecolor{cardink}{HTML}{1D1D1F}
\definecolor{cardmuted}{HTML}{6E6E73}
\definecolor{reasbg}{HTML}{F5F5F7}\definecolor{reasacc}{HTML}{1D1D1F}
\definecolor{dialbg}{HTML}{F5F5F7}\definecolor{dialacc}{HTML}{1D1D1F}
\definecolor{biobg}{HTML}{F5F5F7}\definecolor{bioacc}{HTML}{1D1D1F}
\par\smallskip\noindent
\begin{minipage}{\linewidth}
\begin{tikzpicture}
\node [fill=reasbg,rounded corners=6pt,inner sep=7pt,outer sep=0pt] {%
  \begin{minipage}{\dimexpr\linewidth-14pt\relax}
  \sffamily\footnotesize\raggedright\color{cardink}\linespread{1.14}\selectfont
  {\bfseries\color{reasacc} Reasoning chains (3-4 arithmetic steps)}\par\vspace{3pt}
  {\color{cardmuted}\textit{Context (A/B):}} Tomas earns \$15 per hour babysitting. Last week he worked 3 hours on Saturday and 7 hours on Sunday. He spent {\bfseries \$23/\$56} on a birthday present and saved the rest of the money.\par\vspace{2pt}
  {\color{cardmuted}\textit{Query:}} How many dollars did Tomas save? Solve step by step and end with ``Answer: \textless number\textgreater''.\par\vspace{2pt}
  {\color{cardmuted}\textit{Answer (A/B):}} {\bfseries 127/94}
  \end{minipage}%
};
\end{tikzpicture}
\par\vspace{5pt}\noindent
\begin{tikzpicture}[baseline=(card.north)]
\node (card) [fill=dialbg,rounded corners=6pt,inner sep=7pt,outer sep=0pt] {%
  \begin{minipage}[t][92pt][t]{\dimexpr0.488\linewidth-14pt\relax}
  \sffamily\footnotesize\raggedright\color{cardink}\linespread{1.14}\selectfont
  {\bfseries\color{dialacc} Multi-turn dialogue (correction variant)}\par\vspace{3pt}
  {\color{cardmuted}\textit{Turn 1:}} Quick note: the code word for the storage room is falcon.\par\vspace{2pt}
  {\color{cardmuted}\textit{Update (A/B):}} Actually, the code word was changed to {\bfseries harbor/cobalt}. {\color{cardmuted}\textit{[+N filler turns]}}\par\vspace{2pt}
  {\color{cardmuted}\textit{Query:}} What is the code word now?\par\vspace{2pt}
  {\color{cardmuted}\textit{Answer (A/B):}} {\bfseries harbor/cobalt}
  \end{minipage}%
};
\end{tikzpicture}\hfill
\begin{tikzpicture}[baseline=(card.north)]
\node (card) [fill=biobg,rounded corners=6pt,inner sep=7pt,outer sep=0pt] {%
  \begin{minipage}[t][92pt][t]{\dimexpr0.488\linewidth-14pt\relax}
  \sffamily\footnotesize\raggedright\color{cardink}\linespread{1.14}\selectfont
  {\bfseries\color{bioacc} Long-form biography (5 profile attributes)}\par\vspace{3pt}
  {\color{cardmuted}\textit{Profile A (Mireille Fairbanks):}} Omaha, 1965, Waseda University, physicist, Fujitsu.\par\vspace{2pt}
  {\color{cardmuted}\textit{Profile B (Mireille Fairbanks):}} Dresden, 1967, Amherst College, pharmacist, Wipro.\par\vspace{2pt}
  {\color{cardmuted}\textit{Query:}} Write a 120-180-word biography that uses every detail above.\par\vspace{2pt}
  {\color{cardmuted}\textit{Output:}} {\bfseries $\sim$200-word biography using A vs.\ B details}
  \end{minipage}%
};
\end{tikzpicture}
\captionof{figure}{Example items for the three extended generation regimes: a reasoning chain whose $A/B$ contexts differ in one operand, a corrected dialogue fact, and a five-attribute biography profile.}
\label{fig:generation-examples}
\end{minipage}
\par\smallskip
\endgroup

%% file: sections/failure_modes_card.tex
\begingroup
\definecolor{cardink}{HTML}{1D1D1F}
\definecolor{cardmuted}{HTML}{6E6E73}
\definecolor{f1bg}{HTML}{F5F5F7}\definecolor{f1acc}{HTML}{1D1D1F}
\definecolor{f2bg}{HTML}{F5F5F7}\definecolor{f2acc}{HTML}{1D1D1F}
\definecolor{f3bg}{HTML}{F5F5F7}\definecolor{f3acc}{HTML}{1D1D1F}
\par\smallskip\noindent
\begin{minipage}{\linewidth}
\begin{tikzpicture}[baseline=(card.north)]
\node (card) [fill=f1bg,rounded corners=6pt,inner sep=7pt,outer sep=0pt] {%
  \begin{minipage}[t][86pt][t]{\dimexpr0.322\linewidth-14pt\relax}
  \sffamily\footnotesize\raggedright\color{cardink}\linespread{1.15}\selectfont
  {\bfseries\color{f1acc} Partial name blend}\par
  {\color{cardmuted}\textit{Nemotron-30B, SQuAD}}\par\vspace{3pt}
  {\color{cardmuted}Target $B$:} Martin Luther King\par\vspace{2pt}
  {\color{cardmuted}Output:} {\bfseries Martin Luther}\par\vspace{2pt}
  {\color{cardmuted}Truncated/blended names explain why EM is 69.6\% (prefill)/61.4\% ($\mathrm{KV}^\ast$-only).}
  \end{minipage}%
};
\end{tikzpicture}\hfill
\begin{tikzpicture}[baseline=(card.north)]
\node (card) [fill=f2bg,rounded corners=6pt,inner sep=7pt,outer sep=0pt] {%
  \begin{minipage}[t][86pt][t]{\dimexpr0.322\linewidth-14pt\relax}
  \sffamily\footnotesize\raggedright\color{cardink}\linespread{1.15}\selectfont
  {\bfseries\color{f2acc} Outdated-value rollback}\par
  {\color{cardmuted}\textit{Nemotron-30B, Dialogue}}\par\vspace{3pt}
  {\color{cardmuted}Turn 1 $\to$ Update:} falcon $\to$ {\bfseries cobalt}\par\vspace{2pt}
  {\color{cardmuted}Output:} {\bfseries falcon} {\color{cardmuted}(18\% $\mathrm{KV}^\ast$-only)}\par\vspace{2pt}
  {\color{cardmuted}Other 4 checkpoints never revert to the outdated value (0\%).}
  \end{minipage}%
};
\end{tikzpicture}\hfill
\begin{tikzpicture}[baseline=(card.north)]
\node (card) [fill=f3bg,rounded corners=6pt,inner sep=7pt,outer sep=0pt] {%
  \begin{minipage}[t][86pt][t]{\dimexpr0.322\linewidth-14pt\relax}
  \sffamily\footnotesize\raggedright\color{cardink}\linespread{1.15}\selectfont
  {\bfseries\color{f3acc} Deepest-4 edit drift}\par
  {\color{cardmuted}\textit{Qwen local edit, deepest 4}}\par\vspace{3pt}
  {\color{cardmuted}Target $B$:} Johann Sebastian Bach\par\vspace{2pt}
  {\color{cardmuted}Output:} {\bfseries Johann Georg von Strachwitz}\par\vspace{2pt}
  {\color{cardmuted}59-88\% of failures start with $B$'s first word then drift; 0\% revert to $A$.}
  \end{minipage}%
};
\end{tikzpicture}
\captionof{figure}{Three qualitative failure modes observed when KV transfer is incomplete (Nemotron-30B) or restricted to the deepest four attention layers (Qwen local edits).}
\label{fig:failure-modes}
\end{minipage}
\par\smallskip
\endgroup

%% file: sections/state_suffix_example.tex
\begingroup
\definecolor{sufbg}{HTML}{F5F5F7}
\definecolor{sufacc}{HTML}{1D1D1F}
\definecolor{cardink}{HTML}{1D1D1F}
\definecolor{cardmuted}{HTML}{6E6E73}
\par\smallskip\noindent
\begin{minipage}{\linewidth}
\begin{tikzpicture}
\node [fill=sufbg,rounded corners=6pt,inner sep=7pt,outer sep=0pt] {%
  \begin{minipage}{\dimexpr\linewidth-14pt\relax}
  \sffamily\footnotesize\raggedright\color{cardink}\linespread{1.14}\selectfont
  {\bfseries\color{sufacc} Example: answer-changing and same-answer prefixes}\par\vspace{3pt}
  {\color{cardmuted}\textit{Shared query:}} What is the access word for cabinet Falcon?\par\vspace{3pt}
  {\color{cardmuted}\textit{A (base):}} The office is in the north wing. The access word for cabinet Falcon is {\bfseries blue}.\par\vspace{2pt}
  {\color{cardmuted}\textit{B (different answer):}} The office is in the north wing. The access word for cabinet Falcon is {\bfseries silver}.\par\vspace{2pt}
  {\color{cardmuted}\textit{C (same answer):}} The office is in the {\bfseries east} wing. The access word for cabinet Falcon is {\bfseries blue}.\par\vspace{3pt}
  {\color{cardmuted}\textit{B changes the queried access word; C changes only the unrelated office location. Shared instructions omitted.}}
  \end{minipage}%
};
\end{tikzpicture}
\captionof{figure}{Example suffix-transfer item. $B$ changes the queried access word, whereas the same-answer control $C$ changes only an unrelated detail.}
\label{fig:state-suffix-example}
\end{minipage}
\par\smallskip
\endgroup